\documentclass[11pt]{article}

\usepackage[preprint]{acl}
\usepackage{hyperref}
\usepackage{url}
\usepackage[utf8]{inputenc} % allow utf-8 input
\usepackage[T1]{fontenc}    % use 8-bit T1 fonts
\usepackage{booktabs}       % professional-quality tables
\usepackage{amsfonts}       % blackboard math symbols
\usepackage{nicefrac}       % compact symbols for 1/2, etc.
\usepackage{microtype}      % microtypography
\usepackage{xcolor}         % colors
\usepackage{graphicx}
\usepackage{wrapfig}
\usepackage[table]{xcolor}
\usepackage{graphicx}
\usepackage{subcaption}
\usepackage{multirow}
\usepackage[most]{tcolorbox}
\usepackage{cite}
\usepackage{threeparttable}
\usepackage{tabularx}
\usepackage{times}
\usepackage{latexsym}
\usepackage{pifont}
\usepackage[T1]{fontenc}
\usepackage[utf8]{inputenc}

\usepackage{microtype}

\usepackage{inconsolata}

\usepackage{graphicx}

\title{Same Math, Different Paths? How Training Data Shapes Reasoning}

\author{%
  \setcounter{footnote}{1}%
  Xinshuai Guo$^{1}$,~Jiayi Kuang$^{2}$,~Yinghui Li$^{1}$\thanks{Corresponding authors.}\\
  \textbf{Haojing Huang}$^{1}$,~\textbf{Zheng Xie}$^{3}$,~\textbf{Hai-Tao Zheng}$^{1}$\footnotemark[2]\\[2pt]
  \large $^{1}$ Tsinghua University, $^{2}$ Sun Yat-sen University, $^{3}$ Nanjing University\\
  \texttt{gxs25@mails.tsinghua.edu.cn}, \texttt{liyinghuihhh@gmail.com}%
}

\begin{document}
\maketitle

\begin{abstract}
Reinforcement learning (RL) has substantially advanced the mathematical
reasoning capabilities of Large Language Models (LLMs). However, how the domain composition of training data shapes target-capability
amplification remains unclear. Motivated by the field-atomic perspective, We study how the source of supervised fine-tuning (SFT) data affects reinforcement learning (RL) gains in a target domain. Beyond final performance, we use ThinkARM’s eight behavior categories to analyze reasoning traces and examine how behavior distributions and transitions relate to answer correctness. We conduct two-stage SFT and RL experiments on the field-atomic mathematics datasets. Our results show that cross-domain SFT can outperform domain-aligned SFT after GRPO. The reasoning transitions associated with correct answers vary across \textbf{\textit{domain capabilities}} and \textbf{\textit{training compositions}}. These findings offer new insight into how reasoning behaviors can guide data selection at different stages of post-training.
\end{abstract}

\section{Introduction}
\label{intro}
In recent years, large language models (LLMs) have made significant progress in language comprehension~\citep{zhenglmsyschat1m, yu2024seqgpt, li2023effectiveness, gong2025eventrelbench, li2025rethinking, bezou2025can, yamamoto2025neuron, xu2025let}, complex reasoning~\citep{ he2025breaking, li2024llms, huang2024lateval, li2025one, huang2026efficient, agarwal2026hypothesis, he2025can}, and multimodal tasks~\citep{zhang2026youtu, li2024towards, thawakar2025llamav, kuang2025express, an2026toward, liu2026tangrampuzzle, zhang2026thinking, zhang2026latent, deitke2025molmo}, gradually demonstrating the potential to approach general intelligence. Against this backdrop, mathematical reasoning has emerged as a crucial benchmark for assessing models' deep cognitive capabilities~\citep{danxin2026measuring, huber2025llms, ruan2026evaluating, kuang2026process,zhang2026chatbot,wu2026recursive,li2026cognitive}, garnering widespread attention. Recent studies, reinforcement learning ~\citep{zhu2025reinforcement, yue2026promoting, jia2026meml, wu2026reasoning}, have improved performance on challenging mathematical benchmarks, further fueling expectations for general-purpose reasoning models.

\begin{figure}[t]
    \centering
    \includegraphics[width=0.5\textwidth]{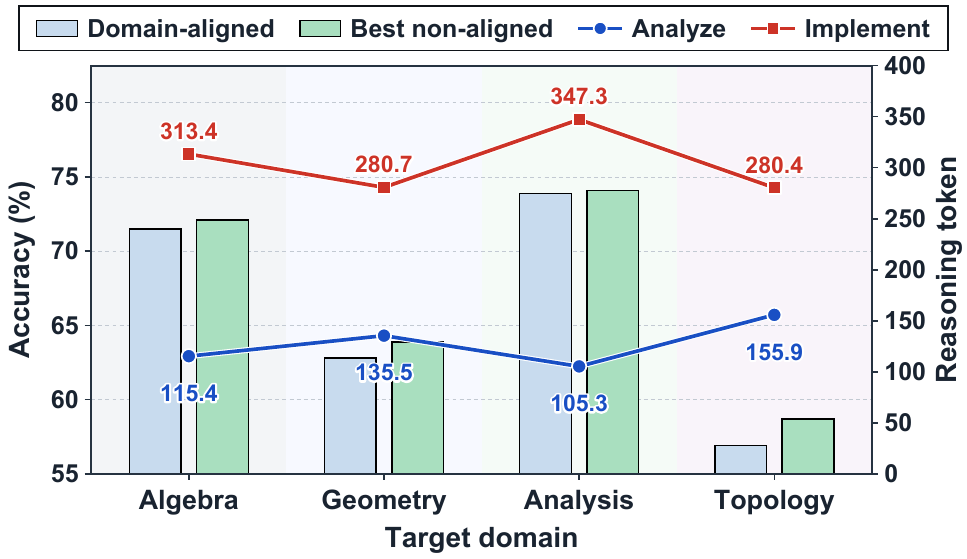}
\caption{
\textbf{Domain alignment and reasoning behavior across mathematical domains.}
Bars compare post-GRPO accuracy of domain-aligned and best non-aligned
initializations on high-difficulty problems \textbf{(left axis)}.
Lines show estimated average token counts for \textit{Analyze} and
\textit{Implement} across five initializations \textbf{(right axis)}.
}
    \label{fig:itro}
\end{figure}

\begin{figure*}[t]
    \centering
    \includegraphics[width=1.0\textwidth]{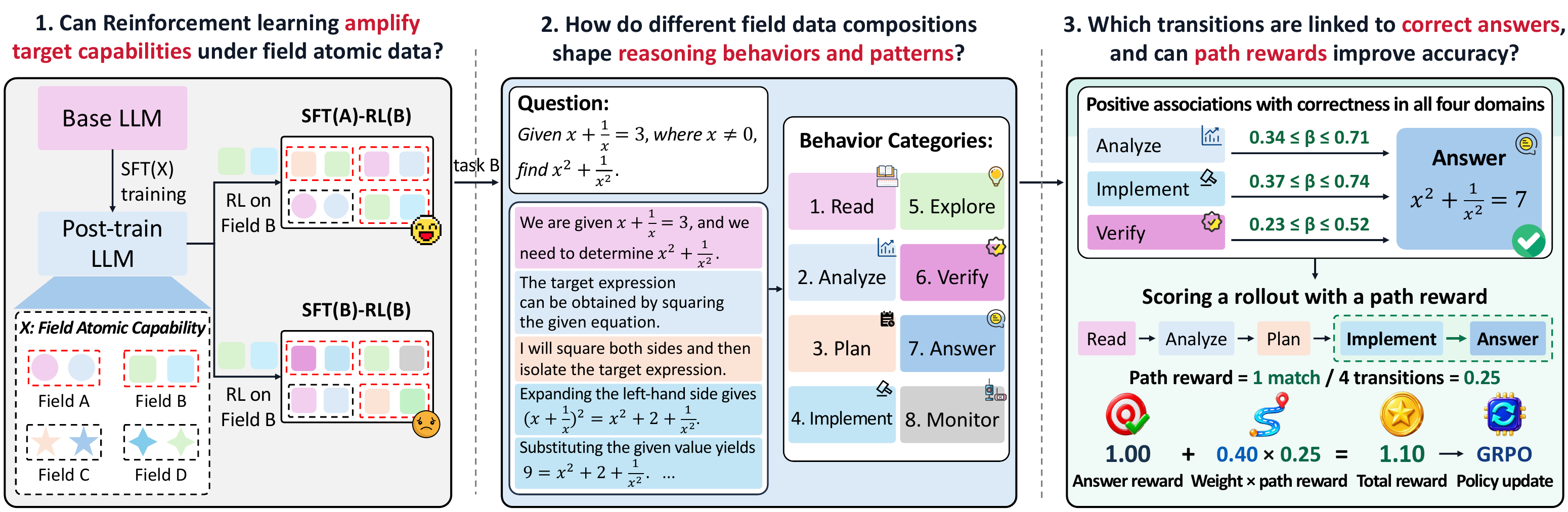}
\caption{\textbf{Overview of target-domain capability amplification and reasoning behavior analysis.}
We compare SFT initializations under target-domain GRPO (left), annotate reasoning traces using ThinkARM's eight behavior categories (center), and examine transition--correctness associations to guide path reward design (right).}
    \label{fig:itro}
\end{figure*}

To improve mathematical reasoning in large language models, researchers have pursued two main approaches: \textbf{(1) advancing training paradigms} and \textbf{(2) scaling reasoning data}. On the training side, reinforcement learning with verifiable rewards enables models to improve through outcome feedback, as demonstrated by DeepSeek-R1~~\citep{guo2025deepseek} and DAPO~~\citep{yu2025dapo}, while on-policy distillation provides dense teacher supervision over trajectories sampled from the student policy~~\citep{li2026rethinkingopd}. On the data side, recent work scales mathematical supervision through problem synthesis, solution augmentation, filtering, and verification. Representative efforts such as OpenMathInstruct-2~~\citep{toshniwal2024openmathinstruct2}, MegaMath~~\citep{zhou2025megamath}, and OpenMathReasoning~~\citep{moshkov2025aimo2} have expanded mathematical training corpora to millions of reasoning examples. However, as gains from scaling models and training data begin to diminish, a central question arises: \textbf{\textit{Do current training paradigms impose a ceiling on LLMs’ mathematical reasoning ability when training data are limited?}}

% \begin{itemize}
%     \item \textit{Does scaling target-aligned data guarantee the strongest
%     capability amplification, or can cross-domain interactions yield greater
%     gains?}

%     \item \textit{Do observed capability gains arise from target-domain data,
%     subsequent optimization, or changes in the underlying reasoning behavior?}
% \end{itemize}

Recent work by Kuang et al.~~\citep{kuang2025atomic} introduces a field-atomic perspective for understanding LLM mathematical reasoning, which has received increasing attention in the LLM community. Their framework reorganizes mathematical data into four field-atomic capabilities---
\colorbox[HTML]{E9EDF2}{\textbf{Algebra}},
\colorbox[HTML]{E8EEFF}{\textbf{Geometry}},
\colorbox[HTML]{E6F5EB}{\textbf{Analysis}}, and
\colorbox[HTML]{F5E8F5}{\textbf{Topology}}
---and evaluates how selectively strengthening one capability affects performance in the others. Their empirical results reveal asymmetric cross-domain transfer, providing preliminary evidence that mathematical capabilities interaction. However, existing analyses leave open how different combinations of domain-specific training data affect performance across training paradigms and which changes in reasoning behavior may explain the resulting differences.

To clarify how field-specific data compositions affect target-domain capability amplification, as is shown in Figure~\ref{fig:itro}, we conduct a controlled study across the four field-atomic capabilities. For each target domain, we compare the base model and four field-specific SFT initializations before and after the same target-domain GRPO, allowing us to examine how the capability foundation established by SFT shapes subsequent reinforcement. We then use a validated LLM annotator and the eight reasoning behaviors defined by ThinkARM~\citep{li2026schoenfeld} to characterize token allocation and transition dynamics in the generated reasoning chains. Finally, we model the conditional associations between these behavioral features and answer correctness at both the \textbf{(1) domain-capability} and \textbf{(2) training-composition} levels, and further validate whether reinforcing positively associated reasoning paths can improve target-domain reasoning. Our analysis reveals four key insights:

\begin{dingautolist}{182}

    \item Cross-domain SFT can outperform in-domain SFT in initial accuracy, GRPO gains, or final accuracy depending on the target.

    \item Reasoning profiles vary by SFT source after identical target-domain GRPO, and cross-domain SFT can yield the profile associated with peak performance.

    \item Despite broadly similar reasoning sequences, transition--correctness associations vary in both strength and direction across target domains and SFT compositions.

    \item Jointly reinforcing high-value reasoning transitions with correctness rewards can improve target-domain reasoning performance beyond composition-based training alone.

\end{dingautolist}

% \begin{figure*}[t]
%     \centering
%     \includegraphics[width=0.95\textwidth]{figures/annotation.pdf}
%     \caption{The illustration of \textbf{reasoning sentences segmenting} and \textbf{behavior annotation process.}}

%     \label{fig:atomic}
% \end{figure*}

\section{Related Work}

\paragraph{Reinforcement Learning and Reasoning Process Modeling in LLMs}
Recent studies have shown that reinforcement learning (RL) is an effective paradigm for enhancing the mathematical reasoning ability of large language models~~\citep{zhang2025legal,wong2025logicpuzzlerl,wang2025offline,tian2026rectify,yadav2026teaching}. Representative work such as \textbf{DeepSeekMath}~~\citep{shao2024deepseekmath} demonstrates that RL can directly incentivize reasoning capability, while \textbf{OREAL}~~\citep{lyu2025exploring} shows that strong performance can be achieved even under binary feedback. At the same time, studies like the \textbf{Reasoning Boundary Paradox}~~\citep{nguyen2025reasoning} reveal potential trade-offs between answer accuracy and the diversity of reasoning paths under RL. Beyond optimizing final outcomes, a growing body of work has focused on modeling intermediate reasoning processes~~\citep{lin2025step, zhang2024agent}, including process supervision, step-level verification, and trajectory-level analysis. For example, \textbf{Let's Verify Step by Step}~~\citep{lightman2023let} introduces step-level supervision to improve reasoning correctness by explicitly validating intermediate steps. These efforts highlight the importance of reasoning dynamics beyond final answer accuracy.

\paragraph{Benchmarks for Mathematical Ability Evaluation}
A growing number of benchmarks have been proposed to evaluate mathematical reasoning in LLMs~~\citep{liu2024mathbench,lu2023mathvista,yang2019learning,li2025refine,lu2025youtu, kuang2026atomica,kuang2026atomicb, wang2026inspire}. \textbf{MATH}~~\citep{hendrycks2021math} and \textbf{GSM8K}~~\citep{cobbe2021training} provide foundational datasets for competition-level and arithmetic reasoning, respectively. More recent benchmarks offer increasingly diverse and challenging problems. \textbf{MathOdyssey}~~\citep{fang2025mathodyssey} spans high-school to university-level problems, while \textbf{FrontierMath}~~\citep{glazer2024frontiermath} targets expert-level mathematical reasoning. \textbf{UGMathBench}~~\citep{xu2025ugmathbench} assesses undergraduate-level mathematical reasoning across a wide range of subject areas. \textbf{RealMath}~~\citep{zhang2025realmath} considers research-level mathematical problems, and \textbf{RBench}~~\citep{guo2025r} evaluates multidisciplinary, graduate-level reasoning ability.

\section{Problem Formulation}

Existing studies on LLM mathematical reasoning primarily rely on final answer accuracy, which makes it difficult to explain why different domain data compositions lead to heterogeneous capability gains. To enable a more fine-grained investigation, we formalize the three research questions and define how they are operationalized in our analysis.

\subsection{RL-based Capability Amplification under Data Compositions}
\label{rq1}

Reinforcement learning is widely used to enhance the reasoning ability of large language models, yet it remains unclear whether its amplification effect is consistent when models are initialized with different field-specific atomic data compositions. For each target domain, we first use domain-specific SFT data to establish different capability initializations and then apply the same target-domain RL training to all initialized models. By comparing target-domain performance before and after RL, we reveal \textit{\textbf{how data composition influences the extent of RL-based capability amplification?}}

\subsection{Fine-Grained Analysis of Reasoning Behaviors}
\label{rq2}

To better explain the performance differences observed in
Section~\ref{rq1}, we further analyze the internal structure of model-generated reasoning processes. We follow the taxonomy introduced by
ThinkARM~~\citep{li2026schoenfeld}, as it provides a theory-grounded and
sentence-level representation of mathematical reasoning behaviors based on
Schoenfeld's Episode Theory~~\citep{schoenfeld1985mathematical}. The taxonomy contains eight behaviors: \textbf{Read}, \textbf{Analyze}, \textbf{Plan}, \textbf{Implement}, \textbf{Explore}, \textbf{Verify}, \textbf{Answer}, and \textbf{Monitor}. Given a reasoning trace $r_i$, we segment it into sentences and assign each sentence a behavioral label:
\begin{equation}
\begin{aligned}
r_i     &\rightarrow (s_{i,1},\ldots,s_{i,L_i}), \\
s_{i,t} &\rightarrow e_{i,t}, \quad e_{i,t}\in\mathcal{E},
\end{aligned}
\end{equation}
where $\mathcal{E}$ denotes the eight behavior categories.

Let $\tau_{i,t}$ denote the token count of sentence $s_{i,t}$. For model $m$,
target domain $T$, and behavior $c$, its token-level proportion is defined as:
\begin{equation}
P_{m,d}(c)=
\frac{\sum_{i\in\mathcal{D}_{m,d}}\sum_{t=1}^{L_i}
\tau_{i,t}\mathbb{I}(e_{i,t}=c)}
{\sum_{i\in\mathcal{D}_{m,d}}\sum_{t=1}^{L_i}\tau_{i,t}}.
\end{equation}
We compare these token-level proportions and average response lengths across the Base and four domain-specific SFT initializations after target-domain RL to examine how training-data composition reshapes reasoning behaviors. Appendix~\ref{app:annotation_protocol} provides further details on the annotation protocol.

\begin{table*}[t]
\centering
\caption{%
\textbf{Performance of Qwen2.5-Math and models initialized by SFT on different data
and after GRPO on each target domain $T$.}
Change ($\Delta$) reports the performance change before and after RL.
\textsuperscript{\dag} denotes the domain-aligned initialization;
bold values indicate the best result in each column within a target-domain block.}
\label{tab:rq1_main}

\definecolor{resultshead}{rgb}{0.90666,0.94510,0.97804}
\definecolor{rqAlgebra}{HTML}{F3F5F7}
\definecolor{rqGeometry}{HTML}{F7F9FF}
\definecolor{rqAnalysis}{HTML}{F5FBF7}
\definecolor{rqTopology}{HTML}{F9F4FA}

\newcommand{\rqHeadGap}{%
\dimexpr\aboverulesep+\cmidrulewidth+\belowrulesep\relax}

\small
\setlength{\tabcolsep}{10.5pt}
\renewcommand{\arraystretch}{0.92}

\resizebox{\textwidth}{!}{%
\begin{tabular}{l|ccc|ccc|ccc}
\toprule
\rowcolor{resultshead}
  & \multicolumn{3}{c|}{\textbf{Before GRPO($T$)}}
  & \multicolumn{3}{c|}{\textbf{After GRPO($T$)}}
  & \multicolumn{3}{c}{\textbf{Change ($\Delta$)}} \\
\noalign{\begingroup
  \color{resultshead}%
  \hrule height\rqHeadGap
  \kern-\rqHeadGap
\endgroup}
\cmidrule(lr){2-4}\cmidrule(lr){5-7}\cmidrule(lr){8-10}
\rowcolor{resultshead}
\multirow{-2}{*}[\rqHeadGap]{\textbf{SFT Source}}
  & \textbf{Low} & \textbf{High} & \textbf{Avg.}
  & \textbf{Low} & \textbf{High} & \textbf{Avg.}
  & \textbf{Low} & \textbf{High} & \textbf{Avg.} \\
\midrule

\rowcolor{rqAlgebra}
\multicolumn{10}{c}{\textbf{\textit{Algebra Capability}}} \\
\midrule
\rowcolor{rqAlgebra}
Base
  & 86.0 & 68.3 & 77.2
  & 87.0 & \textbf{72.5} & 79.8
  & +1.0 & \textbf{+4.2} & \textbf{+2.6} \\
\rowcolor{rqAlgebra}
Algebra\textsuperscript{\dag}
  & 86.3 & \textbf{69.4} & \textbf{77.9}
  & \textbf{88.7} & 71.5 & 80.1
  & \textbf{+2.4} & +2.1 & +2.3 \\
\rowcolor{rqAlgebra}
Geometry
  & 85.9 & 69.1 & 77.5
  & 87.8 & 72.1 & 80.0
  & +1.9 & +3.0 & +2.5 \\
\rowcolor{rqAlgebra}
Analysis
  & 86.1 & 69.1 & 77.6
  & 88.4 & 71.7 & 80.1
  & +2.3 & +2.6 & +2.5 \\
\rowcolor{rqAlgebra}
Topology
  & \textbf{86.8} & 68.6 & 77.7
  & 88.5 & 71.8 & \textbf{80.2}
  & +1.7 & +3.2 & +2.5 \\
\midrule

\rowcolor{rqGeometry}
\multicolumn{10}{c}{\textbf{\textit{Geometry Capability}}} \\
\midrule
\rowcolor{rqGeometry}
Base
  & 64.1 & 57.9 & 61.0
  & 64.7 & 63.3 & 64.0
  & +0.6 & +5.4 & +3.0 \\
\rowcolor{rqGeometry}
Algebra
  & 64.8 & 59.5 & 62.2
  & \textbf{66.3} & 62.5 & 64.4
  & +1.5 & +3.0 & +2.3 \\
\rowcolor{rqGeometry}
Geometry\textsuperscript{\dag}
  & \textbf{65.0} & \textbf{59.9} & \textbf{62.5}
  & 64.2 & 62.8 & 63.5
  & -0.8 & +2.9 & +1.1 \\
\rowcolor{rqGeometry}
Analysis
  & 64.8 & 59.4 & 62.1
  & 64.4 & 63.0 & 63.7
  & -0.4 & +3.6 & +1.6 \\
\rowcolor{rqGeometry}
Topology
  & 63.4 & 58.2 & 60.8
  & 65.2 & \textbf{63.9} & \textbf{64.6}
  & \textbf{+1.8} & \textbf{+5.7} & \textbf{+3.8} \\
\midrule

\rowcolor{rqAnalysis}
\multicolumn{10}{c}{\textbf{\textit{Analysis Capability}}} \\
\midrule
\rowcolor{rqAnalysis}
Base
  & 75.5 & 68.3 & 71.9
  & \textbf{77.9} & 73.9 & \textbf{75.9}
  & \textbf{+2.4} & \textbf{+5.6} & \textbf{+4.0} \\
\rowcolor{rqAnalysis}
Algebra
  & 76.6 & \textbf{71.0} & 73.8
  & 76.7 & 73.6 & 75.2
  & +0.1 & +2.6 & +1.4 \\
\rowcolor{rqAnalysis}
Geometry
  & 76.4 & 70.0 & 73.2
  & 77.7 & 73.6 & 75.7
  & +1.3 & +3.6 & +2.5 \\
\rowcolor{rqAnalysis}
Analysis\textsuperscript{\dag}
  & 76.7 & \textbf{71.0} & 73.9
  & 77.2 & 73.9 & 75.6
  & +0.5 & +2.9 & +1.7 \\
\rowcolor{rqAnalysis}
Topology
  & \textbf{77.3} & 70.6 & \textbf{74.0}
  & 77.4 & \textbf{74.1} & 75.8
  & +0.1 & +3.5 & +1.8 \\
\midrule

\rowcolor{rqTopology}
\multicolumn{10}{c}{\textbf{\textit{Topology Capability}}} \\
\midrule
\rowcolor{rqTopology}
Base
  & 52.2 & 56.2 & 54.2
  & 52.1 & 57.4 & 54.8
  & -0.1 & +1.2 & +0.6 \\
\rowcolor{rqTopology}
Algebra
  & 53.5 & \textbf{56.3} & \textbf{54.9}
  & \textbf{56.2} & \textbf{58.7} & \textbf{57.5}
  & \textbf{+2.7} & \textbf{+2.4} & \textbf{+2.6} \\
\rowcolor{rqTopology}
Geometry
  & 53.6 & 55.4 & 54.5
  & 52.7 & 56.9 & 54.8
  & -0.9 & +1.5 & +0.3 \\
\rowcolor{rqTopology}
Analysis
  & 53.2 & 55.7 & 54.5
  & 55.6 & 57.1 & 56.4
  & +2.4 & +1.4 & +1.9 \\
\rowcolor{rqTopology}
Topology\textsuperscript{\dag}
  & \textbf{53.9} & 54.7 & 54.3
  & 55.2 & 56.9 & 56.1
  & +1.3 & +2.2 & +1.8 \\
\bottomrule
\end{tabular}%
}
\end{table*}

\subsection{Reasoning-Transition Dynamics and Correctness Association}
\label{Transition}

We extend the aggregate behavior analysis in Section~\ref{rq2} by modeling
directed transitions between adjacent behaviors, including self-transitions. For each response, the feature vector includes log-transformed length, eight behavior-token proportions, and counts of all $8\times8$ transitions, with features standardized within each target domain across training compositions.

\paragraph{Composition-Specific Modeling.}
To examine how data composition changes the reasoning patterns associated with the same target capability, we fit a class-balanced L2-regularized logistic regression separately for each target domain $d$ and training composition $m$:
\begin{equation}
\begin{aligned}
&\Pr(y_i=1\mid\mathbf{x}_i,d,m) \\
&\quad = \sigma\!\left(
    \alpha_{d,m}
    + \widetilde{\mathbf{x}}_i^{\top}\boldsymbol{\beta}_{d,m}
\right),
\end{aligned}
\end{equation}
where $y_i$ denotes answer correctness and $\boldsymbol{\beta}_{d,m}$ represents the conditional associations between reasoning features and correctness for training composition $m$ in target domain $d$.
\begin{table*}[t]
\centering
\caption{%
\textbf{Token-level distributions (\%) of the eight behaviors after
target-domain GRPO.} Avg. Tok. denotes the average number of tokens per response.}
\label{tab:rq2_behavior_distribution}

\definecolor{resultshead}{rgb}{0.90666,0.94510,0.97804}
\definecolor{rqAlgebra}{HTML}{F3F5F7}
\definecolor{rqGeometry}{HTML}{F7F9FF}
\definecolor{rqAnalysis}{HTML}{F5FBF7}
\definecolor{rqTopology}{HTML}{F9F4FA}

\newcommand{\rqHeadGap}{%
\dimexpr\aboverulesep+\cmidrulewidth+\belowrulesep\relax}

\small
\setlength{\tabcolsep}{10.5pt}
\renewcommand{\arraystretch}{0.92}

\resizebox{\textwidth}{!}{%
\begin{tabular}{l|cccccccc|c}
\toprule
\rowcolor{resultshead}
  & \multicolumn{8}{c|}{\textbf{Percentage (\%)}}
  & \\
\noalign{\begingroup
  \color{resultshead}%
  \hrule height\rqHeadGap
  \kern-\rqHeadGap
\endgroup}
\cmidrule(lr){2-9}
\rowcolor{resultshead}
\multirow{-2}{*}[\rqHeadGap]{\textbf{SFT Source}}
  & \textbf{Read} & \textbf{Ana} & \textbf{Plan} & \textbf{Imp}
  & \textbf{Exp}  & \textbf{Ver} & \textbf{Ans}  & \textbf{Mon}
  & \multirow{-2}{*}[\rqHeadGap]{\textbf{Avg. Tok.}} \\
\midrule

\rowcolor{rqAlgebra}
\multicolumn{10}{c}{\textbf{\textit{Algebra Capability}}} \\
\midrule
\rowcolor{rqAlgebra}
Base & 5.59 & 21.84 & 8.92 & 54.19 & 0.30 & 2.73 & 6.36 & 0.08 & 533 \\
\rowcolor{rqAlgebra}
Algebra\textsuperscript{\dag} & 4.99 & 18.80 & 8.46 & 54.41 & 0.40 & 2.80 & 5.70 & 4.44 & 594 \\
\rowcolor{rqAlgebra}
Geometry & 5.73 & 20.91 & 8.98 & 53.90 & 0.38 & 3.07 & 6.46 & 0.57 & 546 \\
\rowcolor{rqAlgebra}
Analysis & 5.01 & 19.01 & 8.74 & 54.53 & 0.62 & 3.45 & 5.75 & 2.89 & 596 \\
\rowcolor{rqAlgebra}
Topology & 4.94 & 19.70 & 8.41 & 54.47 & 0.54 & 3.25 & 5.61 & 3.07 & 616 \\
\midrule

\rowcolor{rqGeometry}
\multicolumn{10}{c}{\textbf{\textit{Geometry Capability}}} \\
\midrule
\rowcolor{rqGeometry}
Base & 7.79 & 24.41 & 7.47 & 52.25 & 0.21 & 1.43 & 6.38 & 0.04 & 537 \\
\rowcolor{rqGeometry}
Algebra & 6.96 & 24.30 & 7.04 & 53.52 & 0.25 & 1.86 & 5.93 & 0.14 & 567 \\
\rowcolor{rqGeometry}
Geometry\textsuperscript{\dag} & 7.36 & 23.70 & 7.32 & 53.75 & 0.31 & 1.77 & 5.58 & 0.21 & 570 \\
\rowcolor{rqGeometry}
Analysis & 7.69 & 25.26 & 7.38 & 51.83 & 0.20 & 1.40 & 6.19 & 0.05 & 531 \\
\rowcolor{rqGeometry}
Topology & 8.32 & 27.43 & 8.00 & 46.85 & 0.34 & 1.76 & 6.94 & 0.35 & 508 \\
\midrule

\rowcolor{rqAnalysis}
\multicolumn{10}{c}{\textbf{\textit{Analysis Capability}}} \\
\midrule
\rowcolor{rqAnalysis}
Base & 4.97 & 19.05 & 9.72 & 58.41 & 0.18 & 1.79 & 5.81 & 0.07 & 570 \\
\rowcolor{rqAnalysis}
Algebra & 4.59 & 18.04 & 9.37 & 60.16 & 0.09 & 1.81 & 5.61 & 0.32 & 583 \\
\rowcolor{rqAnalysis}
Geometry & 4.55 & 17.57 & 9.52 & 59.18 & 0.31 & 2.00 & 5.71 & 1.15 & 583 \\
\rowcolor{rqAnalysis}
Analysis\textsuperscript{\dag} & 4.72 & 18.00 & 9.63 & 59.68 & 0.18 & 1.73 & 5.74 & 0.32 & 576 \\
\rowcolor{rqAnalysis}
Topology & 4.61 & 17.78 & 9.59 & 60.54 & 0.17 & 1.73 & 5.41 & 0.18 & 601 \\
\midrule

\rowcolor{rqTopology}
\multicolumn{10}{c}{\textbf{\textit{Topology Capability}}} \\
\midrule
\rowcolor{rqTopology}
Base & 7.37 & 26.25 & 10.42 & 45.33 & 0.38 & 3.29 & 6.48 & 0.50 & 579 \\
\rowcolor{rqTopology}
Algebra & 6.80 & 24.19 & 10.02 & 45.54 & 0.37 & 4.12 & 6.87 & 2.10 & 652 \\
\rowcolor{rqTopology}
Geometry & 7.54 & 26.27 & 10.42 & 44.61 & 0.40 & 3.40 & 6.41 & 0.95 & 586 \\
\rowcolor{rqTopology}
Analysis & 7.15 & 25.91 & 10.08 & 46.13 & 0.38 & 3.61 & 6.50 & 0.23 & 619 \\
\rowcolor{rqTopology}
Topology\textsuperscript{\dag} & 6.94 & 24.37 & 9.92 & 46.38 & 0.36 & 3.61 & 6.67 & 1.76 & 637 \\
\bottomrule
\end{tabular}%
}
\end{table*}

\begin{figure*}[t]
    \centering
    \includegraphics[width=0.95\textwidth]
    {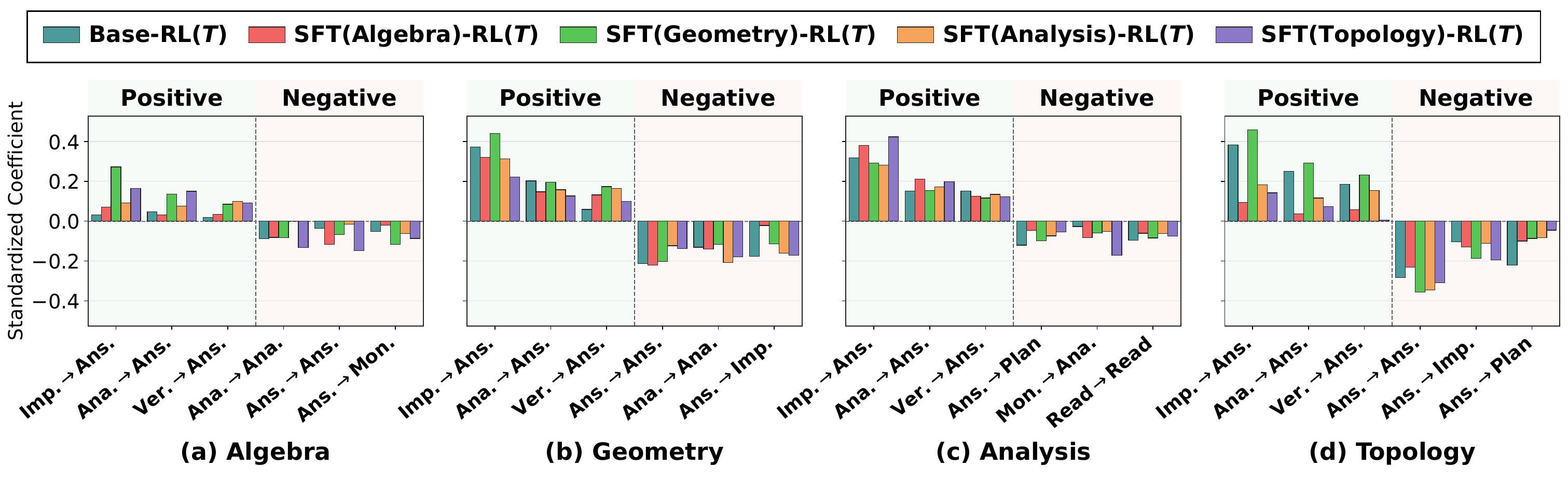}
    \caption{
    \textbf{Associations between representative reasoning transitions and answer correctness.} Each domain shows the three strongest positive (left) and negative (right) associations by mean standardized coefficient.
    }
    \label{fig:domain_transition_association}
\end{figure*}

\paragraph{Domain-Capability Modeling.}
To identify the reasoning patterns associated with a target capability as a
whole, we pool responses from all five training compositions and estimate a
shared coefficient vector while controlling for composition-specific baseline
differences:
\begin{equation}
\begin{aligned}
&\min_{\boldsymbol{\alpha}_{d},\,\boldsymbol{\beta}_{d}}
  -\frac{1}{N_d}\sum_{i=1}^{N_d}
  \left[
  \begin{aligned}
  &y_i\log\hat{y}_i \\
  &{}+ (1-y_i)\log(1-\hat{y}_i)
  \end{aligned}
  \right] \\
&\qquad {}+ \lambda\lVert\boldsymbol{\beta}_{d}\rVert_2^2, \\[2pt]
&\hat{y}_i = \sigma\!\left(
    \alpha_{d,m_i}
    + \widetilde{\mathbf{x}}_i^{\top}\boldsymbol{\beta}_{d}
  \right).
\end{aligned}
\end{equation}
Here, $N_d$ is the total number of responses in target domain $d$,
$\alpha_{d,m_i}$ controls for the training composition that produces response $i$, and the shared coefficient vector $\boldsymbol{\beta}_{d}$ characterizes the reasoning patterns associated with answer correctness at the overall domain-capability level. To reduce the influence of rarely observed transitions, we restrict the feature ranking to transitions occurring in at least 5\% of responses under each training composition. All 64 transitions
remain included in model fitting.

\begin{table*}[t]
\centering
\caption{%
\textbf{Domain-level associations with answer correctness.}
We rank up to ten features per domain and sign by $|\beta|$.
Transitions must occur in at least 5\% of responses under each
training composition.}
\label{tab:domain_level_features}

\definecolor{rqAlgebra}{HTML}{F7F8FA}
\definecolor{rqGeometry}{HTML}{FAFBFF}
\definecolor{rqAnalysis}{HTML}{F8FCF9}
\definecolor{rqTopology}{HTML}{FCF8FC}
\definecolor{rqPositive}{HTML}{F7FBF8}
\definecolor{rqNegative}{HTML}{FDF8F6}

\small
\setlength{\tabcolsep}{3.8pt}
\renewcommand{\arraystretch}{1.08}

\resizebox{\textwidth}{!}{%
\begin{tabular}{
  >{\columncolor{rqPositive}}c >{\columncolor{rqPositive}}l >{\columncolor{rqPositive}}r
  >{\columncolor{rqNegative}}c >{\columncolor{rqNegative}}l >{\columncolor{rqNegative}}r |
  >{\columncolor{rqPositive}}c >{\columncolor{rqPositive}}l >{\columncolor{rqPositive}}r
  >{\columncolor{rqNegative}}c >{\columncolor{rqNegative}}l >{\columncolor{rqNegative}}r
}
\toprule
\multicolumn{6}{c|}{\cellcolor{rqAlgebra}\textbf{\textit{Algebra Capability}}}
& \multicolumn{6}{c}{\cellcolor{rqGeometry}\textbf{\textit{Geometry Capability}}} \\
\cmidrule(lr){1-6}\cmidrule(lr){7-12}
\multicolumn{3}{c}{\cellcolor{rqPositive}\textbf{Positive Association}}
& \multicolumn{3}{c|}{\cellcolor{rqNegative}\textbf{Negative Association}}
& \multicolumn{3}{c}{\cellcolor{rqPositive}\textbf{Positive Association}}
& \multicolumn{3}{c}{\cellcolor{rqNegative}\textbf{Negative Association}} \\
\cmidrule(lr){1-3}\cmidrule(lr){4-6}
\cmidrule(lr){7-9}\cmidrule(lr){10-12}
\textbf{\#} & \textbf{Feature} & $\boldsymbol{\beta}$
& \textbf{\#} & \textbf{Feature} & $\boldsymbol{\beta}$
& \textbf{\#} & \textbf{Feature} & $\boldsymbol{\beta}$
& \textbf{\#} & \textbf{Feature} & $\boldsymbol{\beta}$ \\
\midrule
1 & Trans (Imp $\rightarrow$ Ans) & +0.37 & 1 & Length (Total) & -0.85
  & 1 & Trans (Ana $\rightarrow$ Ans) & +0.61 & 1 & Length (Total) & -0.59 \\
2 & Trans (Ana $\rightarrow$ Ans) & +0.34 & 2 & Ratio (Ans) & -0.24
  & 2 & Trans (Imp $\rightarrow$ Ans) & +0.59 & 2 & Trans (Imp $\rightarrow$ Ana) & -0.24 \\
3 & Ratio (Imp) & +0.25 & 3 & Ratio (Mon) & -0.22
  & 3 & Trans (Ver $\rightarrow$ Ans) & +0.32 & 3 & Ratio (Ana) & -0.23 \\
4 & Trans (Ver $\rightarrow$ Ans) & +0.23 & 4 & Ratio (Ana) & -0.14
  & 4 & Ratio (Imp) & +0.30 & 4 & Ratio (Read) & -0.19 \\
5 & Trans (Read $\rightarrow$ Imp) & +0.08 & 5 & Ratio (Read) & -0.09
  & 5 & Trans (Ana $\rightarrow$ Imp) & +0.27 & 5 & Trans (Ans $\rightarrow$ Ans) & -0.19 \\
6 & Trans (Plan $\rightarrow$ Ana) & +0.07 & 6 & Ratio (Exp) & -0.08
  & 6 & Trans (Ana $\rightarrow$ Read) & +0.10 & 6 & Trans (Ana $\rightarrow$ Ana) & -0.12 \\
7 & Trans (Plan $\rightarrow$ Imp) & +0.06 & 7 & Trans (Read $\rightarrow$ Plan) & -0.06
  & 7 & Trans (Plan $\rightarrow$ Imp) & +0.09 & 7 & Ratio (Mon) & -0.11 \\
8 & Trans (Plan $\rightarrow$ Plan) & +0.04 & 8 & Trans (Ans $\rightarrow$ Ans) & -0.05
  & 8 & Trans (Read $\rightarrow$ Imp) & +0.05 & 8 & Trans (Imp $\rightarrow$ Plan) & -0.11 \\
9 & Ratio (Ver) & +0.03 & 9 & Trans (Ana $\rightarrow$ Plan) & -0.05
  & 9 & Trans (Plan $\rightarrow$ Read) & +0.04 & 9 & Trans (Plan $\rightarrow$ Ana) & -0.10 \\
10 & Trans (Imp $\rightarrow$ Ver) & +0.03 & 10 & Trans (Ana $\rightarrow$ Ana) & -0.03
   & 10 & Trans (Read $\rightarrow$ Read) & +0.03 & 10 & Ratio (Ver) & -0.10 \\
\midrule

\multicolumn{6}{c|}{\cellcolor{rqAnalysis}\textbf{\textit{Analysis Capability}}}
& \multicolumn{6}{c}{\cellcolor{rqTopology}\textbf{\textit{Topology Capability}}} \\
\cmidrule(lr){1-6}\cmidrule(lr){7-12}
\multicolumn{3}{c}{\cellcolor{rqPositive}\textbf{Positive Association}}
& \multicolumn{3}{c|}{\cellcolor{rqNegative}\textbf{Negative Association}}
& \multicolumn{3}{c}{\cellcolor{rqPositive}\textbf{Positive Association}}
& \multicolumn{3}{c}{\cellcolor{rqNegative}\textbf{Negative Association}} \\
\cmidrule(lr){1-3}\cmidrule(lr){4-6}
\cmidrule(lr){7-9}\cmidrule(lr){10-12}
\textbf{\#} & \textbf{Feature} & $\boldsymbol{\beta}$
& \textbf{\#} & \textbf{Feature} & $\boldsymbol{\beta}$
& \textbf{\#} & \textbf{Feature} & $\boldsymbol{\beta}$
& \textbf{\#} & \textbf{Feature} & $\boldsymbol{\beta}$ \\
\midrule
1 & Trans (Imp $\rightarrow$ Ans) & +0.66 & 1 & Length (Total) & -0.82
  & 1 & Trans (Imp $\rightarrow$ Ans) & +0.74 & 1 & Length (Total) & -0.45 \\
2 & Trans (Ana $\rightarrow$ Ans) & +0.52 & 2 & Ratio (Ans) & -0.19
  & 2 & Trans (Ana $\rightarrow$ Ans) & +0.71 & 2 & Trans (Ans $\rightarrow$ Ans) & -0.36 \\
3 & Trans (Ver $\rightarrow$ Ans) & +0.35 & 3 & Ratio (Read) & -0.11
  & 3 & Trans (Ver $\rightarrow$ Ans) & +0.52 & 3 & Ratio (Read) & -0.26 \\
4 & Trans (Ana $\rightarrow$ Imp) & +0.17 & 4 & Trans (Read $\rightarrow$ Read) & -0.09
  & 4 & Ratio (Imp) & +0.27 & 4 & Trans (Imp $\rightarrow$ Ana) & -0.24 \\
5 & Trans (Imp $\rightarrow$ Imp) & +0.13 & 5 & Ratio (Ana) & -0.05
  & 5 & Trans (Ana $\rightarrow$ Imp) & +0.24 & 5 & Trans (Plan $\rightarrow$ Ana) & -0.17 \\
6 & Ratio (Imp) & +0.12 & 6 & Ratio (Exp) & -0.05
  & 6 & Trans (Read $\rightarrow$ Read) & +0.14 & 6 & Ratio (Mon) & -0.14 \\
7 & Trans (Plan $\rightarrow$ Ana) & +0.08 & 7 & Trans (Imp $\rightarrow$ Ana) & -0.02
  & 7 & Trans (Mon $\rightarrow$ Imp) & +0.13 & 7 & Ratio (Ana) & -0.13 \\
8 & Trans (Read $\rightarrow$ Imp) & +0.08 & 8 & Trans (Read $\rightarrow$ Plan) & -0.01
  & 8 & Ratio (Ans) & +0.07 & 8 & Trans (Imp $\rightarrow$ Imp) & -0.13 \\
9 & Trans (Ana $\rightarrow$ Ana) & +0.07 & 9 & -- & --
  & 9 & Trans (Read $\rightarrow$ Imp) & +0.07 & 9 & Ratio (Exp) & -0.12 \\
10 & Trans (Ans $\rightarrow$ Ans) & +0.07 & 10 & -- & --
   & 10 & Trans (Read $\rightarrow$ Ana) & +0.07 & 10 & Trans (Imp $\rightarrow$ Ver) & -0.11 \\
\bottomrule
\end{tabular}%
}
\end{table*}

\paragraph{Target-Path-Driven Validation.}
We test whether rewarding selected reasoning transitions improves
target-domain accuracy. Given the behavior set $\mathcal{E}$, we use
the estimated coefficients to select directed transitions positively
associated with answer correctness. The selected set $\mathcal{P}$
remains fixed throughout GRPO and satisfies
\begin{equation}
\label{eq:path_target_set}
\mathcal{P}\subseteq\mathcal{E}\times\mathcal{E},
\qquad 0<|\mathcal{P}|<|\mathcal{E}|^2.
\end{equation}
Given a sequence of $L_i\geq 2$ behavior labels
$\mathbf{e}_i=(e_{i,1},\ldots,e_{i,L_i})$, we define the path reward
as the fraction of adjacent transitions in the sequence that belong
to $\mathcal{P}$.
\begin{equation}
\label{eq:path_fraction}
r_{\mathrm{path}}(\mathbf{e}_i;\mathcal{P}) =
\frac{1}{L_i-1}\sum_{t=1}^{L_i-1}
\mathbb{I}\left[(e_{i,t},e_{i,t+1})\in\mathcal{P}\right].
\end{equation}
We count repeated matches separately. If annotation fails or yields
fewer than two labels, the path reward is zero. We add the weighted
path reward to the correctness reward for each rollout, even when
the final answer is incorrect. More details are provided in
Appendix~\ref{app:path_reward}.

\begin{table*}[t]
\centering
\caption{
\textbf{Validation of path-reward reinforcement for target-domain reasoning.} $S$ denotes the best-performing non-domain-aligned source configuration under different domain capability.
}
\label{tab:path_reward}

\definecolor{resultshead}{rgb}{0.90666,0.94510,0.97804}
\definecolor{rqAlgebra}{HTML}{F3F5F7}
\definecolor{rqGeometry}{HTML}{F7F9FF}
\definecolor{rqAnalysis}{HTML}{F5FBF7}
\definecolor{rqTopology}{HTML}{F9F4FA}

\newcommand{\rqHeadGap}{%
\dimexpr\aboverulesep+\cmidrulewidth+\belowrulesep\relax}

\small
\setlength{\tabcolsep}{10.5pt}
\renewcommand{\arraystretch}{1.18}
\resizebox{\textwidth}{!}{%
\begin{tabular}{
    >{\columncolor{resultshead}}l
    *{2}{>{\columncolor{rqAlgebra}}c}
    *{2}{>{\columncolor{rqGeometry}}c}
    *{2}{>{\columncolor{rqAnalysis}}c}
    *{2}{>{\columncolor{rqTopology}}c}
}
\toprule
\cellcolor{resultshead}
& \multicolumn{2}{c}{\cellcolor{rqAlgebra}\textbf{Algebra}}
& \multicolumn{2}{c}{\cellcolor{rqGeometry}\textbf{Geometry}}
& \multicolumn{2}{c}{\cellcolor{rqAnalysis}\textbf{Analysis}}
& \multicolumn{2}{c}{\cellcolor{rqTopology}\textbf{Topology}} \\
\noalign{\kern-\dimexpr\ht\csname @arstrutbox\endcsname
  +\dp\csname @arstrutbox\endcsname-\rqHeadGap\relax}
\cellcolor{resultshead}\\
\noalign{\kern-\rqHeadGap}
\cmidrule(lr){2-3}\cmidrule(lr){4-5}
\cmidrule(lr){6-7}\cmidrule(lr){8-9}
\cellcolor{resultshead}\multirow{-2}{*}[\rqHeadGap]{\textbf{Model}}
& \textbf{Low} & \textbf{High}
& \textbf{Low} & \textbf{High}
& \textbf{Low} & \textbf{High}
& \textbf{Low} & \textbf{High} \\
\midrule
Qwen2.5-Math
& 86.0 & 68.3
& 64.1 & 57.9
& 75.5 & 68.3
& 52.2 & 56.2 \\

\midrule
\multicolumn{9}{c}{\textbf{\textit{Multiple Domain Composition}}} \\
\midrule

SFT($T$)-RL($T$)
& \textbf{88.7} & 71.5
& 64.2 & 62.8
& 77.2 & 73.9
& 55.2 & 56.9 \\

SFT($S$)-RL($T$)
& 88.5 & 71.8
& 65.2 & \textbf{63.9}
& 77.4 & 74.1
& \textbf{56.2} & \textbf{58.7} \\

\midrule
\multicolumn{9}{c}{\textbf{\textit{Target Domain Reinforcement}}} \\
\midrule

Base-RL($T$)
& 87.0 & 72.5
& 64.7 & 63.3
& 77.9 & 73.9
& 52.1 & 57.4 \\

\hspace*{0.55em}%
\smash{\tikz[baseline=-0.55ex]{%
    \draw[-stealth, line width=0.55pt, rounded corners=1.4pt]
        (0,0.94em) |- (0.75em,0);
}}%
\hspace{0.25em}\textbf{+ PathReward}\hspace*{0.95em}
& 88.4 & \textbf{73.0}
& \textbf{65.5} & 63.5
& \textbf{78.4} & \textbf{74.3}
& 55.8 & 57.2 \\

\bottomrule
\end{tabular}%
}
\end{table*}

\section{Experiments Setup}
\label{exp_setup}

\subsection{Field Atomic Datasets}

We adopt the field atomic datasets proposed by Kuang et al.~~\citep{kuang2025atomic}, which are constructed from diverse mathematical benchmarks, including MATH~~\citep{hendrycks2021math}, GSM8K~~\citep{cobbe2021training}, Gaokao-Bench~~\citep{zhang2023evaluating}, OlympiadBench~~\citep{he2024olympiadbench}, and MMLU~~\citep{wang2024mmlu}. The original problems are reclassified into four mathematical domains—algebra, geometry, analysis, and topology—through template-based rules and LLM-assisted annotation, with balanced train/test splits. Dataset statistics are reported in Appendix~\ref{data}.

\subsection{Training and Evaluation Protocol}

\paragraph{Training Paradigm}
We conduct experiments on two representative mathematical reasoning backbones, \textbf{Qwen2.5-Math-Instruct-7B}~~\citep{yang2024qwen2technicalreport} and \textbf{MetaMath-Mistral-7B}~~\citep{yu2023metamath}, to evaluate the robustness of our findings across models. We adopt a two-stage training paradigm of supervised fine-tuning (SFT) followed by reinforcement learning (RL) on 2$\times$A100 80GB GPUs. 
In the second stage, we apply GRPO~~\citep{shao2024deepseekmath} with rewards based on answer correctness. Detailed settings are provided in Appendix~\ref{exp}.

\paragraph{Evaluation Protocol}
We follow standard Chain-of-Thought (CoT) prompting, requiring the model to generate step-by-step reasoning and enclose the final answer within \texttt{\textbackslash boxed\{\}} for reliable extraction. Final performance is evaluated using exact-match accuracy against reference answers.

\section{Analysis and discussion}

\subsection{Analysis of Capability Amplification under Domain Data Compositions}
\label{5.1}

\paragraph{Limited Capability Amplification of In-Field Alignment.}
Table~\ref{tab:rq1_main} shows that a stronger in-domain initialization does not consistently translate into better final performance. In both algebra and geometry, weaker cross-domain initializations can benefit more from GRPO and ultimately outperform their in-domain counterparts. This reversal is particularly pronounced in geometry, where SFT(Topology) moves from the lowest average accuracy before GRPO to the highest after GRPO. Moreover, SFT(Topology) improves across both difficulty levels, while SFT(Geometry) experiences a decline in accuracy on easier problems, illustrating how the SFT source can facilitate or hinder subsequent reinforcement. Similar trends are observed in Appendix~\ref{appendix_backbone}. These findings suggest that effective adaptation also depends on whether the source data provides complementary reasoning patterns for the target capability.

\paragraph{Effective Transfer Source Varies across Target Domains.}
The most effective initialization varies across target domains. After GRPO, SFT(Topology) achieves the highest average accuracy in algebra and geometry, while Base leads in analysis and SFT(Algebra) in topology. Base starts with the lowest accuracy and achieves the largest GRPO gains in both algebra and analysis, yet remains last in algebra and rises to first in analysis. These results suggest that different SFT sources induce distinct reasoning patterns whose effectiveness depends on how they interact with target-domain reinforcement. This motivates a fine-grained analysis of reasoning behaviors and their transitions in the following section.

\subsection{Analysis of Reasoning Behaviors under Different Data Compositions}
\label{5.2}

\paragraph{Target Capabilities Induce Distinct Reasoning Profiles.}
Table~\ref{tab:rq2_behavior_distribution} shows distinct reasoning profiles across target domains. Algebra is more execution-oriented, with approximately 54\% of tokens allocated to \textit{Implement} across all initializations. Compared with geometry, algebra allocates a larger proportion to \textit{Plan} and a smaller proportion to \textit{Analyze}, suggesting greater emphasis on symbolic procedures, whereas geometry emphasizes structural relationships. The contrast is more pronounced between analysis and topology. Analysis exhibits the highest proportion of \textit{Implement} (58.4--60.5\%), while topology exhibits the lowest (44.6--46.4\%). Notably, topology produces the longest average reasoning traces across all five initializations and consistently allocates the largest proportions to \textit{Plan} and \textit{Verify}, reflecting greater attention to strategic planning and intermediate validation.

\paragraph{Behavioral Alignment Does Not Follow Domain Alignment.}
Behavioral profiles also vary across SFT sources within the same target domain. After GRPO(Geometry), the Geometry- and Algebra-initialized models allocate over 53\% of tokens to \textit{Implement}, while the Topology-initialized model allocates 46.85\% and devotes larger shares to \textit{Analyze}, \textit{Plan}, and \textit{Monitor}. In particular, its proportion of \textit{Analyze} reaches 27.43\%, the highest among all five initializations. Despite producing the shortest average reasoning trace (508 tokens), the latter achieves the best final geometry performance (Table~\ref{tab:rq1_main}), suggesting that effective transfer need not require longer reasoning or greater execution intensity. This observation motivates further analysis of how behavioral transitions relate to answer correctness across different target domains.

\subsection{Analysis of Capability Amplification Depends on Specific Reasoning Patterns}
\label{analysis_transition}

\paragraph{Shared and Domain-Specific Transfer Patterns.}
Table~\ref{tab:domain_level_features} shows that \textit{Analyze $\rightarrow$ Answer} and \textit{Implement $\rightarrow$ Answer} exhibit the strongest positive associations with correctness across all four domains, highlighting the importance of consolidating intermediate reasoning into conclusions. \textit{Verify $\rightarrow$ Answer} also shows consistently positive associations across domains, particularly in topology. Geometry favors \textit{Plan $\rightarrow$ Implement}, while topology favors \textit{Monitor $\rightarrow$ Implement}, suggesting distinct roles for planning and self-monitoring before execution. The association of \textit{Answer $\rightarrow$ Answer} even reverses between analysis ($\beta=+0.07$) and topology ($\beta=-0.36$). Appendix~\ref{app:transition_matrices} provides the complete transition-frequency matrices.

\begin{figure*}[t]
    \centering
    \includegraphics[width=0.9\textwidth]
    {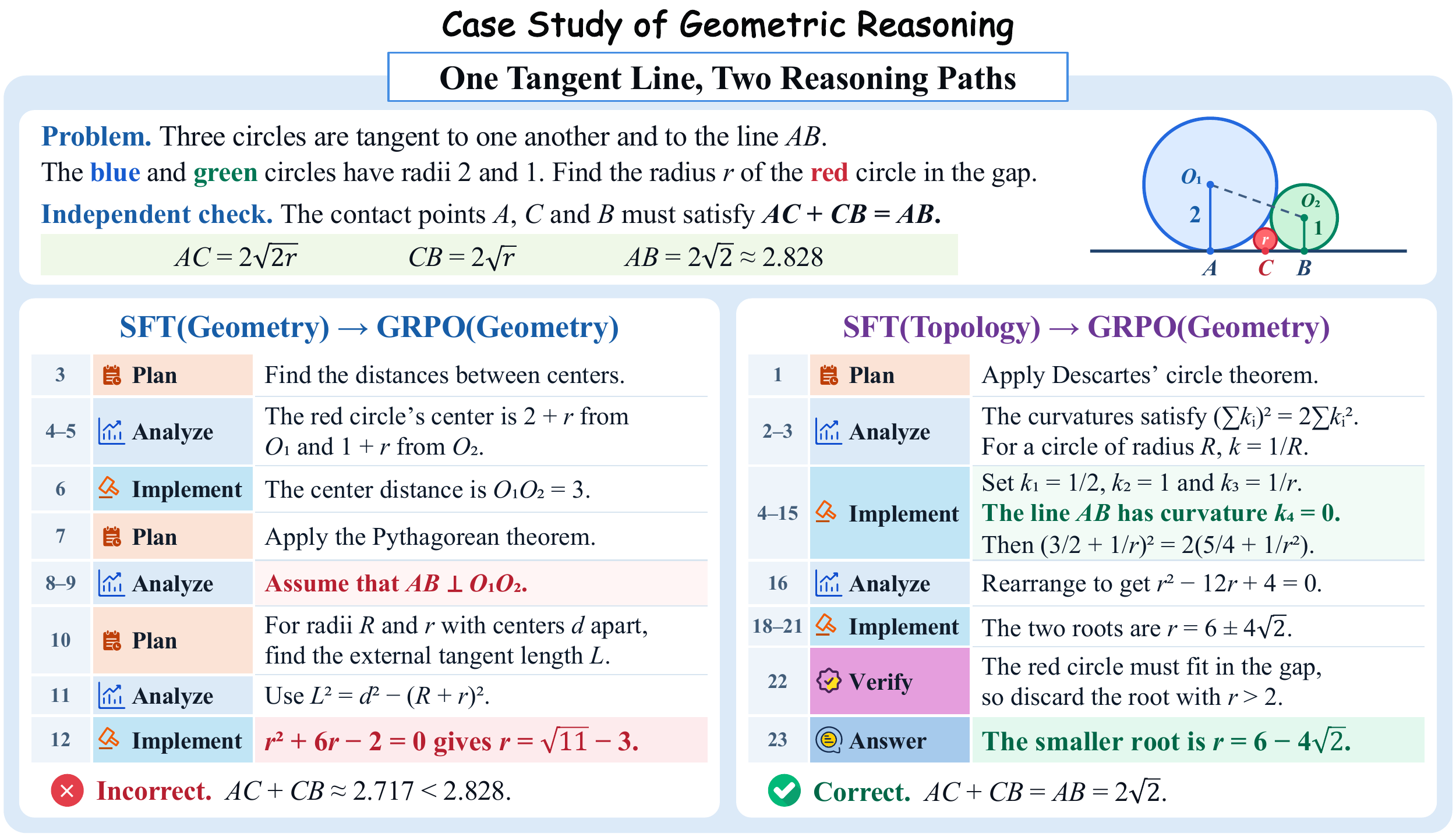}
\caption{
\textbf{The case study.} Different SFT initializations yield distinct reasoning for finding the red circle's radius.
}
    \label{fig:case_study}
\end{figure*}

\paragraph{Data composition reconfigures the predictive role of transitions.}
Figure~\ref{fig:domain_transition_association} shows that transition--correctness associations vary substantially across SFT sources within each target domain. Although \textit{Implement$\rightarrow$Answer} is positively associated with correctness across domains, its strength varies by source, particularly in topology. \textit{Answer$\rightarrow$Answer} is consistently negative in algebra, geometry, and topology, whereas \textit{Answer$\rightarrow$Plan} and \textit{Monitor$\rightarrow$Analyze} exhibit stronger negative associations in analysis. These results suggest that SFT composition shapes the predictive role of individual transitions. Full coefficient matrices are provided in Appendix~\ref{appendix_tran}.

\paragraph{Path-Reward Validation of High-Value Reasoning Patterns.}
We reward \textbf{\textit{Analyze $\rightarrow$ Answer}}, \textbf{\textit{Implement $\rightarrow$ Answer}}, and \textbf{\textit{Verify $\rightarrow$ Answer}} for their consistently positive associations with correctness. Adding path rewards to Base-RL$(T)$ improves accuracy in seven of eight settings (Table~\ref{tab:path_reward}), with the largest gain on Topology-low ($52.1 \rightarrow 55.8$). Gains average 1.6 percentage points on easier problems versus 0.2 on harder ones. The model performs best on Algebra-high, Geometry-low, and both Analysis settings. These results suggest that path rewards complement correctness-based RL.

\subsection{Case Study.}
Figure~\ref{fig:case_study} compares the reasoning trajectories of two models with different SFT initializations on the same geometry problem after GRPO(Geometry). Although both models seek the radius of the red circle, they exhibit distinct behavioral patterns. The geometry-initialized model repeatedly alternates between \textit{Plan} and \textit{Analyze} without verifying its geometric assumptions, resulting in an incorrect answer. In contrast, the topology-initialized model applies Descartes' circle theorem and transitions from \textit{Implement} to \textit{Verify}, eliminating the infeasible solution. This example highlights how SFT initialization shapes reasoning trajectories and the importance of timely verification.

\section{Conclusion}

In this work, we investigate how SFT data composition shapes gains from target-domain GRPO across four mathematical domains. Cross-domain SFT can yield larger gains and higher final accuracy than domain-aligned SFT. Our analysis of ThinkARM's eight behaviors reveals distinct reasoning profiles even after identical target-domain GRPO. Associations between reasoning transitions and correctness vary in strength and direction across domains and training compositions. Reinforcing high-value transitions alongside correctness rewards improves performance in seven of eight settings. Future work will explore behavior-aware data selection and reward design across broader reasoning tasks.

\section*{Limitations}

Our study covers a limited range of models and mathematical domains, and the eight ThinkARM behaviors may not capture all fine-grained differences among reasoning trajectories. In future work, we plan to examine more model families and training compositions across a broader range of reasoning tasks. This will allow us to investigate which reasoning patterns transfer across domains and how these patterns can inform data selection and reward design at different stages of post-training.

\section*{Ethics Statement}
We obtained explicit permission from the dataset author to use the mathematical data in this study. Mathematics students annotated a subset of model-generated reasoning trajectories to assess the reliability of automated behavior annotations. The annotation process involved no sensitive or personally identifiable information. We acknowledge that automated annotations may introduce biases and encourage careful interpretation of the resulting behavioral analyses.

\section*{LLM Usage Statement}
We used LLMs to annotate model-generated reasoning trajectories according to ThinkARM's eight behavior categories, with annotation reliability assessed against human annotations. We also used LLMs to assist with manuscript drafting, language refinement, and figure preparation. The authors reviewed the LLM-assisted content and take full responsibility for the accuracy, integrity, and conclusions of this work.

\bibliography{custom}

\appendix

\begin{table*}[htbp]
\centering

\definecolor{resultshead}{rgb}{0.90666,0.94510,0.97804}
\definecolor{rqAlgebra}{HTML}{F3F5F7}
\definecolor{rqGeometry}{HTML}{F7F9FF}
\definecolor{rqAnalysis}{HTML}{F5FBF7}
\definecolor{rqTopology}{HTML}{F9F4FA}

\newcommand{\rqRuleGap}[1]{%
    \dimexpr\aboverulesep+#1+\belowrulesep\relax}
\newcommand{\rqFieldFill}[1]{%
    \noalign{\kern-\dimexpr\ht\csname @arstrutbox\endcsname
        +\dp\csname @arstrutbox\endcsname-\rqRuleGap{#1}\relax}%
    \cellcolor{resultshead}\\
    \noalign{\kern-\rqRuleGap{#1}}%
}

\small
\setlength{\tabcolsep}{3.0pt}
\caption{\textbf{Original Data statistics of FIELD atomic capabilities.}}
\label{tab:train_data}

\begin{tabular}{
    >{\columncolor{resultshead}}l
    *{2}{>{\columncolor{rqAlgebra}}c}
    *{2}{>{\columncolor{rqGeometry}}c}
    *{2}{>{\columncolor{rqAnalysis}}c}
    *{2}{>{\columncolor{rqTopology}}c}
}
\toprule
& \multicolumn{2}{c}{\cellcolor{rqAlgebra}Algebra}
& \multicolumn{2}{c}{\cellcolor{rqGeometry}Geometry}
& \multicolumn{2}{c}{\cellcolor{rqAnalysis}Analysis}
& \multicolumn{2}{c}{\cellcolor{rqTopology}Topology} \\
\rqFieldFill{\cmidrulewidth}
\cmidrule(lr){2-3}
\cmidrule(lr){4-5}
\cmidrule(lr){6-7}
\cmidrule(lr){8-9}

\multirow{-2}{*}[\rqRuleGap{\cmidrulewidth}]{Field}
& Level 1 & Level 2
& Level 1 & Level 2
& Level 1 & Level 2
& Level 1 & Level 2 \\
\midrule

Train/Test
& 3813/1277 & 4517/1505
& 3351/1117 & 3391/1331
& 3276/1092 & 4077/1358
& 3336/1112 & 3176/1058 \\

\bottomrule
\end{tabular}
\end{table*}

\section{Additional Details about Data}
\label{data}
To ensure consistency with prior work~~\citep{kuang2025atomic}, we adopt the same field-level atomic training split for all four mathematical domains. In the original benchmark, both the training and test sets are organized into two coarse difficulty levels (\textbf{Level 1} and \textbf{Level 2}). Table~\ref{tab:train_data} reports the train and test data statistics.

\section{Training Details}
\label{exp}
We fine-tune all models using the GRPO algorithm implemented in the Open-Instruct framework. Unless otherwise specified, we use the same training configuration across all experiments. The main hyperparameters are summarized in Table~\ref{tab:grpo_config}.

\begin{table*}[t]
\centering
\small
\caption{\textbf{Main hyperparameters for GRPO training.}}
\label{tab:grpo_config}

\definecolor{resultshead}{rgb}{0.90666,0.94510,0.97804}

\begin{tabular}{ll|ll}
\toprule
\rowcolor{resultshead}
\textbf{Parameter} & \textbf{Value} & \textbf{Parameter} & \textbf{Value} \\
\midrule
Learning rate & $2\times10^{-5}$ & Optimizer & AdamW \\
Batch size per device & 8 & Gradient accumulation steps & 2 \\
Number of epochs & 1 & Precision & bfloat16 \\

Number of generations & 4 & Max model length & 2048 \\
Max completion length & 1024 & vLLM GPU utilization & 0.4 \\

\bottomrule
\end{tabular}
\end{table*}

\begin{table*}[t]
\centering

\definecolor{resultshead}{rgb}{0.90666,0.94510,0.97804}
\definecolor{rqAlgebra}{HTML}{F3F5F7}
\definecolor{rqGeometry}{HTML}{F7F9FF}
\definecolor{rqAnalysis}{HTML}{F5FBF7}
\definecolor{rqTopology}{HTML}{F9F4FA}
\definecolor{rqOverall}{HTML}{F2F2F2}

\caption{
\textbf{Performance of candidate annotators on the human-annotated gold set
across four mathematical domains.} GPT-5.5 shows the highest agreement
with human annotations overall and is used for further large-scale
annotation. The best result in each column is highlighted in bold.
}
\label{tab:annotation_agreement}

\newcommand{\rqHeadGap}{%
    \dimexpr\aboverulesep+\cmidrulewidth+\belowrulesep\relax}

\small
\setlength{\tabcolsep}{6.5pt}
\renewcommand{\arraystretch}{1.10}

\resizebox{\textwidth}{!}{
\begin{tabular}{
    >{\columncolor{resultshead}}l
    *{2}{>{\columncolor{rqAlgebra}}c}
    *{2}{>{\columncolor{rqGeometry}}c}
    *{2}{>{\columncolor{rqAnalysis}}c}
    *{2}{>{\columncolor{rqTopology}}c}
    *{2}{>{\columncolor{rqOverall}}c}
}
\toprule
& \multicolumn{2}{c}{\cellcolor{rqAlgebra}\textbf{Algebra}}
& \multicolumn{2}{c}{\cellcolor{rqGeometry}\textbf{Geometry}}
& \multicolumn{2}{c}{\cellcolor{rqAnalysis}\textbf{Analysis}}
& \multicolumn{2}{c}{\cellcolor{rqTopology}\textbf{Topology}}
& \multicolumn{2}{c}{\cellcolor{rqOverall}\textbf{Overall}} \\
\noalign{\kern-\dimexpr\ht\csname @arstrutbox\endcsname
    +\dp\csname @arstrutbox\endcsname-\rqHeadGap\relax}
\cellcolor{resultshead}\\
\noalign{\kern-\rqHeadGap}
\cmidrule(lr){2-3}
\cmidrule(lr){4-5}
\cmidrule(lr){6-7}
\cmidrule(lr){8-9}
\cmidrule(lr){10-11}

\multirow{-2}{*}[\rqHeadGap]{\textbf{Model}}
& \textbf{Acc.} & \textbf{$\kappa$}
& \textbf{Acc.} & \textbf{$\kappa$}
& \textbf{Acc.} & \textbf{$\kappa$}
& \textbf{Acc.} & \textbf{$\kappa$}
& \textbf{Acc.} & \textbf{$\kappa$} \\

\midrule

GPT-5.5
& \textbf{90.73} & \textbf{85.68}
& \textbf{91.28} & \textbf{87.48}
& 88.87 & 83.30
& \textbf{87.31} & \textbf{82.42}
& \textbf{89.55} & \textbf{84.72} \\

Claude-Opus-4.8
& 89.90 & 84.64
& 90.69 & 86.72
& \textbf{90.09} & \textbf{85.41}
& 84.73 & 79.07
& 88.85 & 83.96 \\

Gemini-3.1-Pro
& 87.08 & 80.13
& 85.51 & 79.34
& 86.66 & 80.07
& 82.22 & 75.28
& 85.37 & 78.70 \\

\bottomrule
\end{tabular}
}
\end{table*}

\begin{table*}[t]
\centering

\definecolor{resultshead}{rgb}{0.90666,0.94510,0.97804}
\definecolor{rqGeometry}{HTML}{F7F9FF}
\definecolor{rqTopology}{HTML}{F9F4FA}

\caption{\textbf{Performance of MetaMath-Mistral-7B before and after target-domain
GRPO on Geometry and Topology.} Each capability block reports Low and High
accuracy before and after GRPO($T$).}
\label{tab:metamath_geometry_topology}

\newcommand{\rqHeadGap}{%
    \dimexpr\aboverulesep+\cmidrulewidth+\belowrulesep\relax}
\newcommand{\rqHeadFill}{%
    \noalign{\kern-\dimexpr\ht\csname @arstrutbox\endcsname
        +\dp\csname @arstrutbox\endcsname-\rqHeadGap\relax}%
    \multicolumn{1}{l!{\hspace{\arrayrulewidth}}}{\cellcolor{resultshead}}\\
    \noalign{\kern-\rqHeadGap}%
}

\small
\setlength{\tabcolsep}{7.0pt}
\renewcommand{\arraystretch}{1.03}

\resizebox{\textwidth}{!}{%
\begin{tabular}{
    >{\columncolor{resultshead}}l|
    *{2}{>{\columncolor{rqGeometry}}c}|
    *{2}{>{\columncolor{rqGeometry}}c}|
    *{2}{>{\columncolor{rqGeometry}}c}|
    *{2}{>{\columncolor{rqTopology}}c}|
    *{2}{>{\columncolor{rqTopology}}c}|
    *{2}{>{\columncolor{rqTopology}}c}
}
\toprule
& \multicolumn{6}{c|}{\cellcolor{rqGeometry}
    \textbf{\textit{Geometry Capability}}}
& \multicolumn{6}{c}{\cellcolor{rqTopology}
    \textbf{\textit{Topology Capability}}} \\
\rqHeadFill
\cmidrule(lr){2-7}
\cmidrule(l){8-13}

& \multicolumn{2}{c|}{\cellcolor{rqGeometry}\textbf{Before GRPO($T$)}}
& \multicolumn{2}{c|}{\cellcolor{rqGeometry}\textbf{After GRPO($T$)}}
& \multicolumn{2}{c|}{\cellcolor{rqGeometry}\textbf{Change ($\Delta$)}}
& \multicolumn{2}{c|}{\cellcolor{rqTopology}\textbf{Before GRPO($T$)}}
& \multicolumn{2}{c|}{\cellcolor{rqTopology}\textbf{After GRPO($T$)}}
& \multicolumn{2}{c}{\cellcolor{rqTopology}\textbf{Change ($\Delta$)}} \\
\rqHeadFill
\cmidrule(lr){2-3}
\cmidrule(lr){4-5}
\cmidrule(lr){6-7}
\cmidrule(lr){8-9}
\cmidrule(lr){10-11}
\cmidrule(lr){12-13}

\multirow{-3}{*}[\dimexpr2\rqHeadGap\relax]{\textbf{SFT Source}}
& \textbf{Low} & \textbf{High}
& \textbf{Low} & \textbf{High}
& \textbf{Low} & \textbf{High}
& \textbf{Low} & \textbf{High}
& \textbf{Low} & \textbf{High}
& \textbf{Low} & \textbf{High} \\

\midrule

Base
& 29.6 & 16.0
& 44.8 & 19.6
& +15.2 & +3.6
& 31.5 & 16.7
& 51.8 & 22.6
& \textbf{+20.3} & +5.9 \\

Algebra
& 32.5 & 17.5
& 46.4 & 21.9
& +13.9 & +4.4
& \textbf{35.6} & 18.2
& \textbf{52.9} & \textbf{24.8}
& +17.3 & \textbf{+6.6} \\

Geometry
& \textbf{35.2} & \textbf{18.9}
& 45.6 & 21.4
& +10.4 & +2.5
& 33.7 & 18.5
& 51.2 & 23.3
& +17.5 & +4.8 \\

Analysis
& 31.6 & 18.6
& 46.1 & 22.3
& +14.5 & +3.7
& 34.2 & \textbf{19.8}
& 34.6 & 23.6
& +0.4 & +3.8 \\

Topology
& 30.1 & 17.3
& \textbf{46.8} & \textbf{23.0}
& \textbf{+16.7} & \textbf{+5.7}
& 35.4 & 19.1
& 51.6 & 24.5
& +16.2 & +5.4 \\

\bottomrule
\end{tabular}%
}
\end{table*}

\section{Additional Experiments and Analysis}

\subsection{Domain Alignment Shows Consistent Limitations across Backbones.}
\label{appendix_backbone}
Table~\ref{tab:metamath_geometry_topology} further examines whether our main finding generalizes to MetaMath-Mistral-7B. The results are consistent with those of the primary backbone: domain-aligned SFT does not reliably produce the strongest final capability or the largest target-domain GRPO gain. For geometry, Geometry SFT provides the strongest initialization, whereas Topology SFT achieves the best post-GRPO performance on both difficulty levels and exhibits larger gains. For topology, Algebra SFT similarly outperforms the domain-aligned Topology initialization after GRPO. This cross-backbone consistency indicates that the limited advantage of domain alignment is not specific to a particular model family; instead, target-domain amplification depends on how the capability foundation induced by the source-domain data interacts with subsequent RL optimization.

% ==================== Algebra ====================
\begin{figure*}[t]
    \centering
    \includegraphics[width=\textwidth]
    {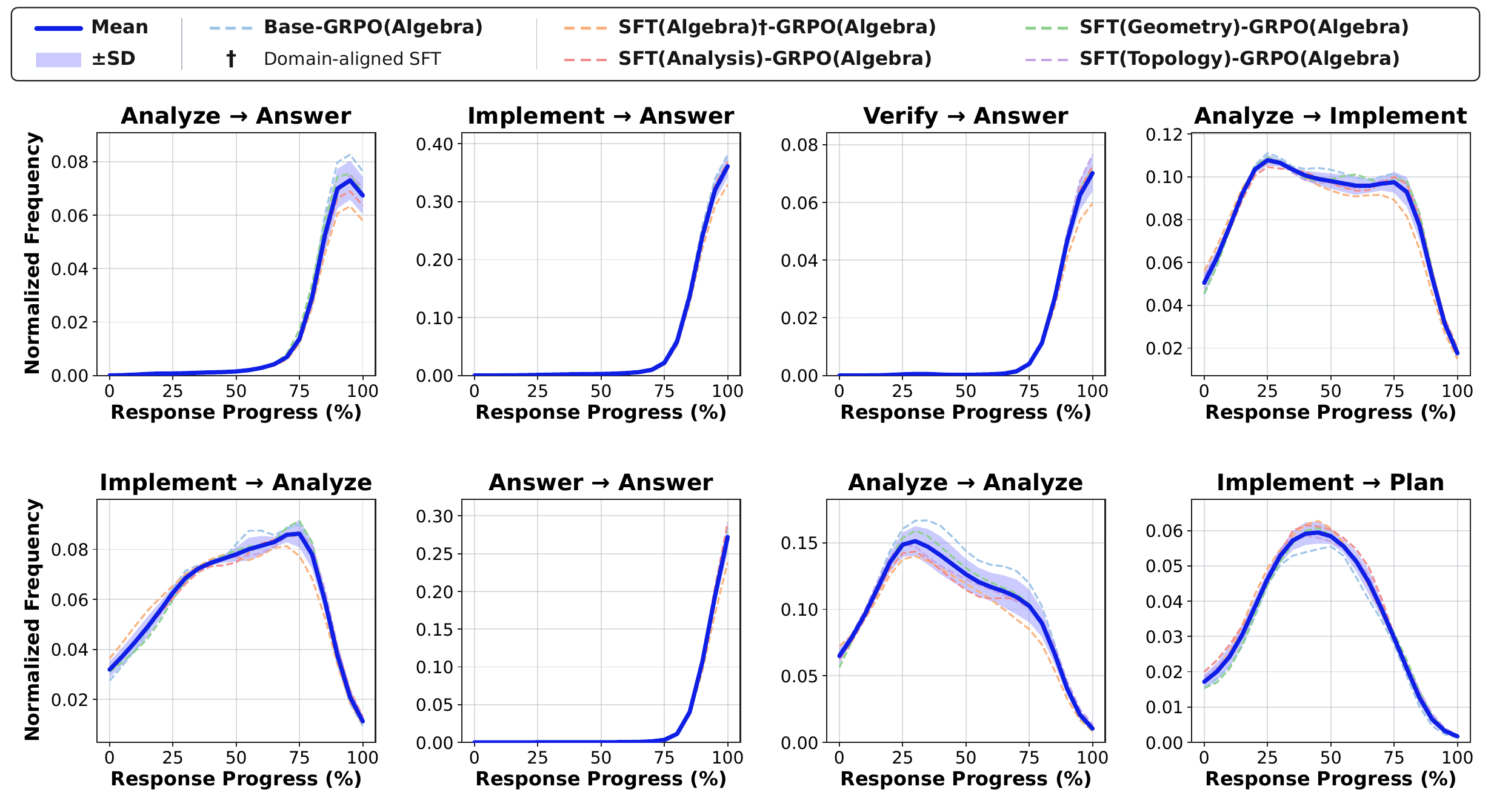}
    \caption{
    \textbf{Temporal distributions of eight representative reasoning-behavior
    transitions on the algebra target domain.}
    The horizontal axis denotes token-normalized response progress, and the
    vertical axis reports the normalized frequency of each transition.
    }
    \label{fig:algebra_transition_progress}
\end{figure*}

\begin{figure*}[t]
    \centering
    \includegraphics[width=\textwidth]
    {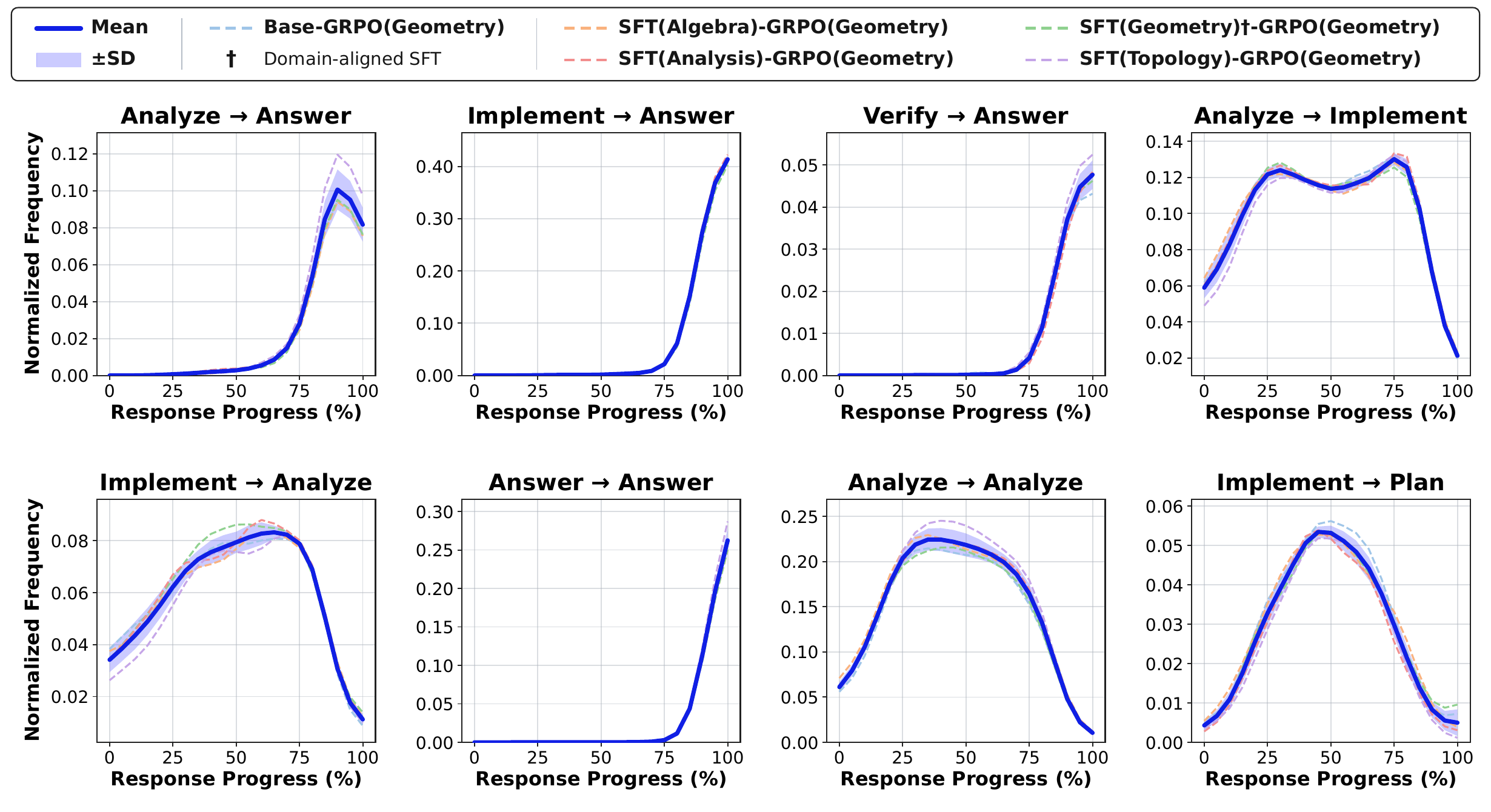}
    \caption{
    \textbf{Temporal distributions of eight representative reasoning-behavior
    transitions on the geometry target domain.}
    The horizontal axis denotes token-normalized response progress, and the
    vertical axis reports the normalized frequency of each transition.
    }
    \label{fig:geometry_transition_progress}
\end{figure*}

% ==================== Analysis ====================
\begin{figure*}[t]
    \centering
    \includegraphics[width=\textwidth]
    {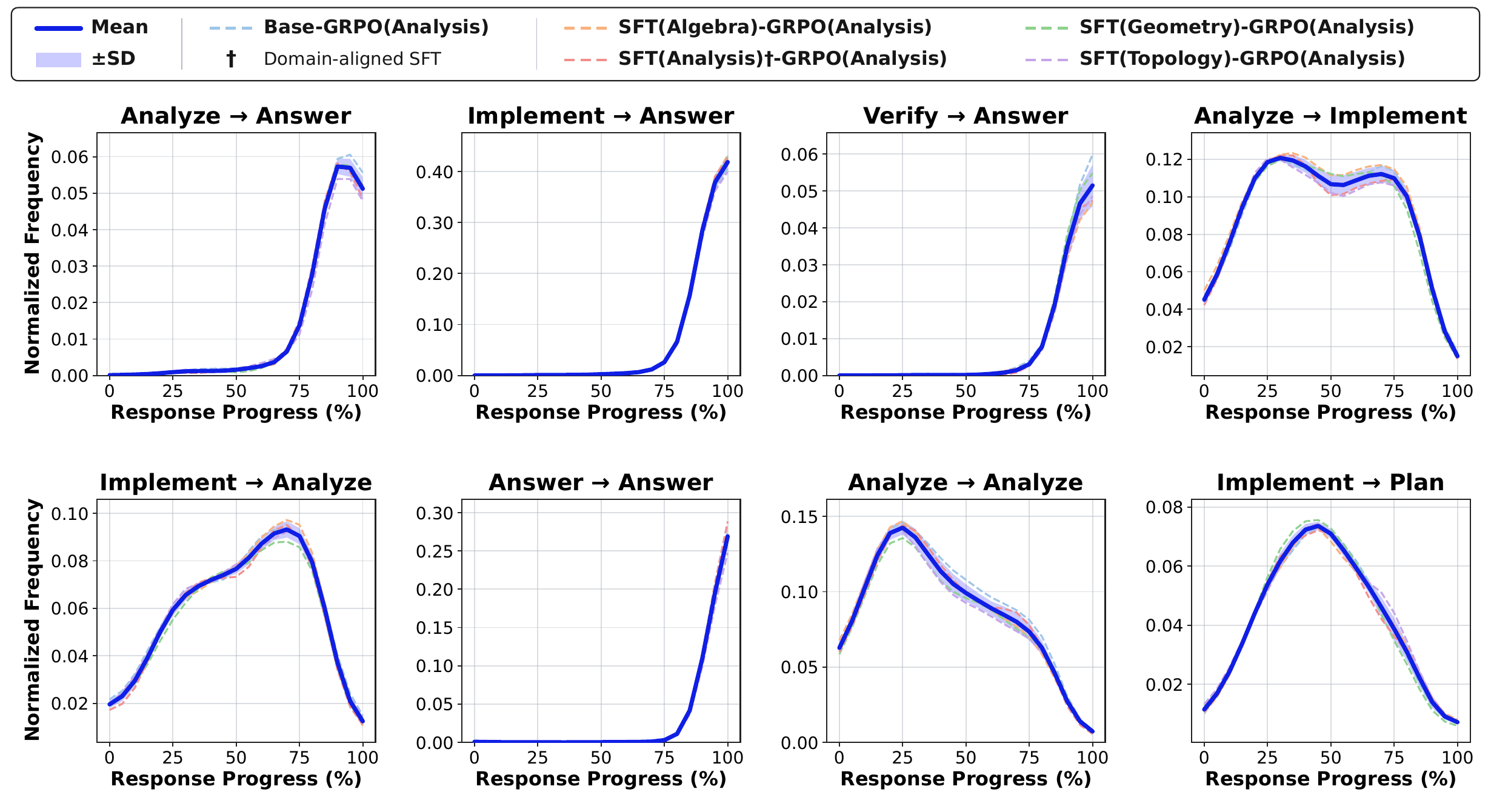}
    \caption{
    \textbf{Temporal distributions of eight representative reasoning-behavior
    transitions on the analysis target domain.}
    The horizontal axis denotes token-normalized response progress, and the
    vertical axis reports the normalized frequency of each transition.
    }
    \label{fig:analysis_transition_progress}
\end{figure*}

% ==================== Topology ====================
\begin{figure*}[t]
    \centering
    \includegraphics[width=\textwidth]
    {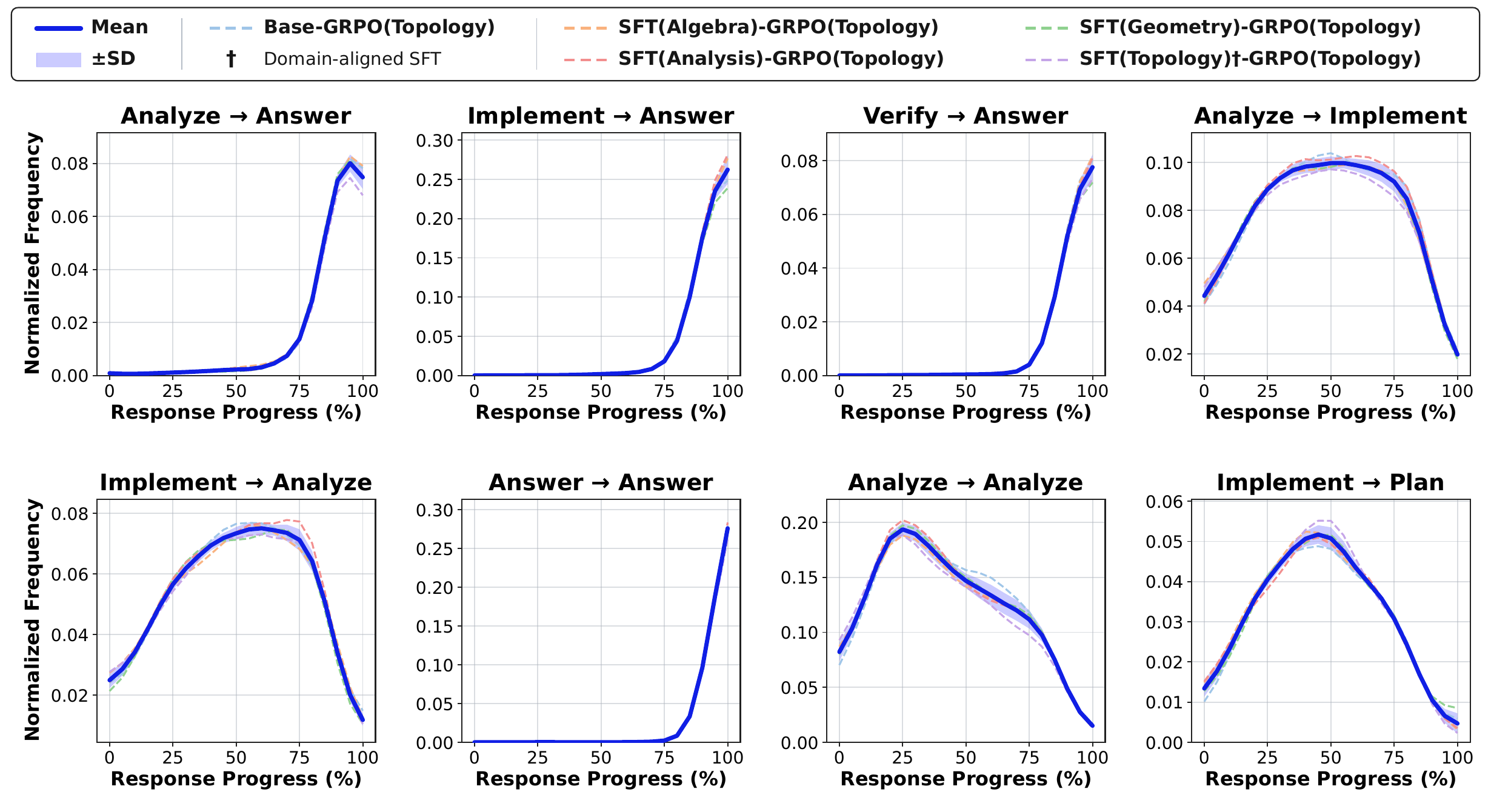}
    \caption{
    \textbf{Temporal distributions of eight representative reasoning-behavior
    transitions on the topology target domain.}
    The horizontal axis denotes token-normalized response progress, and the
    vertical axis reports the normalized frequency of each transition.
    }
    \label{fig:topology_transition_progress}
\end{figure*}

\subsection{Effective Reasoning Favors Forward Progression.}
\label{appendix_progress}

\paragraph{Algebra Combines Early Execution with Iterative Analysis.}
Figure~\ref{fig:algebra_transition_progress} shows that
\textit{Analyze $\rightarrow$ Implement} peaks at approximately 25\%
of response progress across all five initializations and remains relatively
stable throughout the main derivation. Meanwhile,
\textit{Implement $\rightarrow$ Analyze} gradually increases and peaks
around 75\%, suggesting that models increasingly revisit intermediate
results as symbolic manipulations proceed. This temporal relationship
reflects an iterative reasoning process in which analytical deductions
guide mathematical operations and their outcomes inform subsequent
reasoning. Near completion, both transitions decline sharply as
\textit{Implement $\rightarrow$ Answer} becomes dominant, marking the
consolidation of intermediate calculations into the final solution.

\paragraph{Geometry Requires Sustained Structural Analysis.}
As shown in Figure~\ref{fig:geometry_transition_progress}, geometry
exhibits the most sustained \textit{Analyze $\rightarrow$ Analyze}
behavior across the four domains, accounting for over 20\% of transitions
throughout much of the early and middle stages. This pattern suggests
that geometric reasoning involves continued refinement of the problem
representation and structural relationships. Interestingly,
\textit{Analyze $\rightarrow$ Implement} exhibits two distinct peaks
around 30\% and 75\% of response progress, indicating repeated translation
of geometric observations into concrete derivations. The later peak
suggests that models continue to incorporate newly established
relationships into their solution procedures before reaching a conclusion.

\paragraph{Analysis Emphasizes Intermediate Planning and Execution.}
Figure~\ref{fig:analysis_transition_progress} reveals a pronounced
progression from initial analytical reasoning to mathematical execution.
While \textit{Analyze $\rightarrow$ Analyze} peaks early and gradually
declines, \textit{Implement $\rightarrow$ Plan} consistently peaks around
45\% of response progress across all five initializations. This suggests
that intermediate calculations help models determine subsequent solution
strategies. The later increase in
\textit{Implement $\rightarrow$ Analyze} further indicates that models
revisit the implications of derived results as reasoning proceeds.
Near completion, \textit{Implement $\rightarrow$ Answer} reaches
approximately 42\%, the highest peak across all four domains, highlighting
the central role of mathematical execution in deriving final answers.

\paragraph{Topology Places Greater Emphasis on Verification Before Answering.}
Figure~\ref{fig:topology_transition_progress} shows that
\textit{Analyze $\rightarrow$ Analyze} is particularly prominent during
the early stages, while \textit{Analyze $\rightarrow$ Implement} gradually
increases and remains stable throughout the middle stages. This pattern
suggests that models devote considerable reasoning effort to establishing
structural relationships before applying them. Compared with the other
domains, topology exhibits the lowest peak in
\textit{Implement $\rightarrow$ Answer} and the highest peak in
\textit{Verify $\rightarrow$ Answer}. Moreover,
\textit{Analyze $\rightarrow$ Answer} and
\textit{Verify $\rightarrow$ Answer} reach comparable frequencies near
completion, suggesting a greater role for analytical consolidation and
explicit validation in formulating topological conclusions.

\subsection{Domain-Level Behavior Transition Matrices}
\label{app:transition_matrices}

\begin{figure*}[t]
\centering
\includegraphics[width=\textwidth]{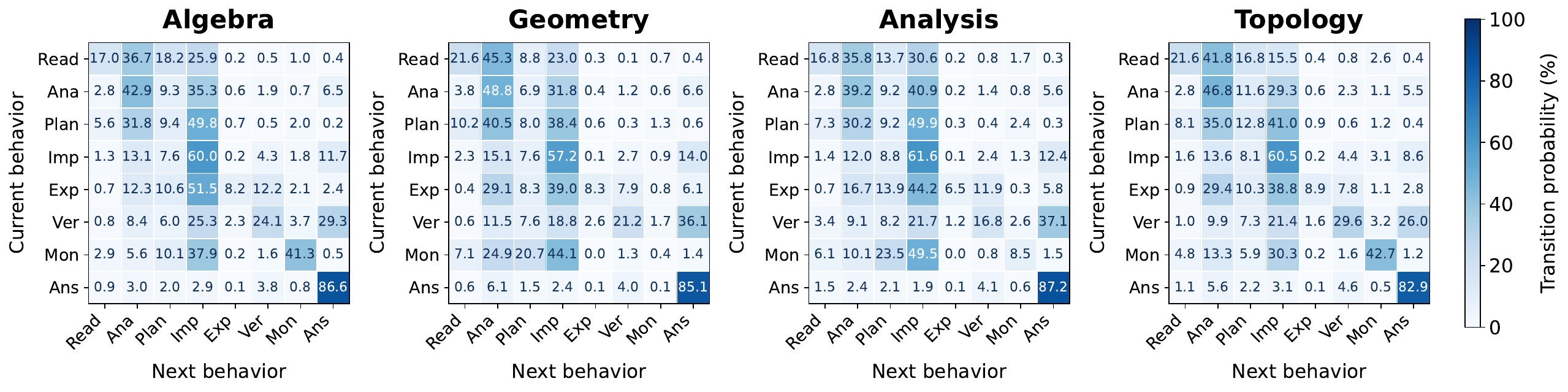}
\caption{Complete \textbf{sentence-level transition matrices} of the
eight ThinkARM behaviors for the four target domains; entries are transition probabilities (\%).}
\label{fig:appendix_transition_matrices}
\end{figure*}

To provide a complete view of the sequential behavior structure, Figure~\ref{fig:appendix_transition_matrices}
reports the full $8\times8$ sentence-level directed transition matrix for each target domain.
Rows denote the current behavior and columns the next behavior. The matrices
show a common concentration on Analyze-to-Analyze, Analyze-to-Implement,
Implement-to-Implement, and Answer-to-Answer transitions, while the relative
mass assigned to planning, verification, and cross-stage transitions varies
across domains. This appendix view complements the coefficient-based RQ3
analysis by describing the overall transition structure without selecting only
the most correctness-associated paths.

\subsection{Transition Associations with Answer Correctness}
\label{appendix_tran}
\begin{figure*}[t]
\centering
\includegraphics[width=\textwidth]{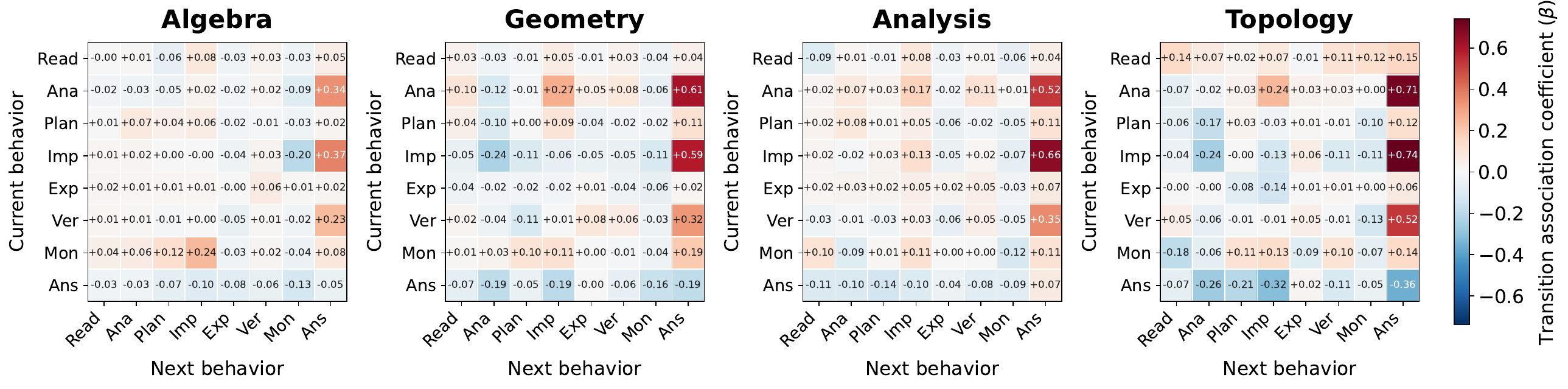}
\caption{\textbf{Pooled domain-level transition-association coefficients} for the eight ThinkARM behaviors.}
\label{fig:appendix_transition_coefficient_matrices}
\end{figure*}

The transition probabilities above describe how often behaviors follow one
another, whereas Figure~\ref{fig:appendix_transition_coefficient_matrices}
summarizes their associations with answer correctness. Each cell is the
coefficient $\beta_{d,p\rightarrow q}$ of a directed transition in the pooled,
domain-capability L2-regularized logistic model. The model additionally
controls for total response length, eight behavior token shares, and model
initialization. Thus, a positive or negative cell indicates a conditional
association with correctness. A shared diverging color scale makes the
magnitude and sign comparable across all four domains.
Figure~\ref{fig:appendix_transition_coefficient_matrices} reports
all 64 transition coefficients per domain without applying the
5\% support threshold used in Table~\ref{tab:domain_level_features}.

\begin{figure*}[t]
    \centering
    \includegraphics[
        width=\textwidth
    ]{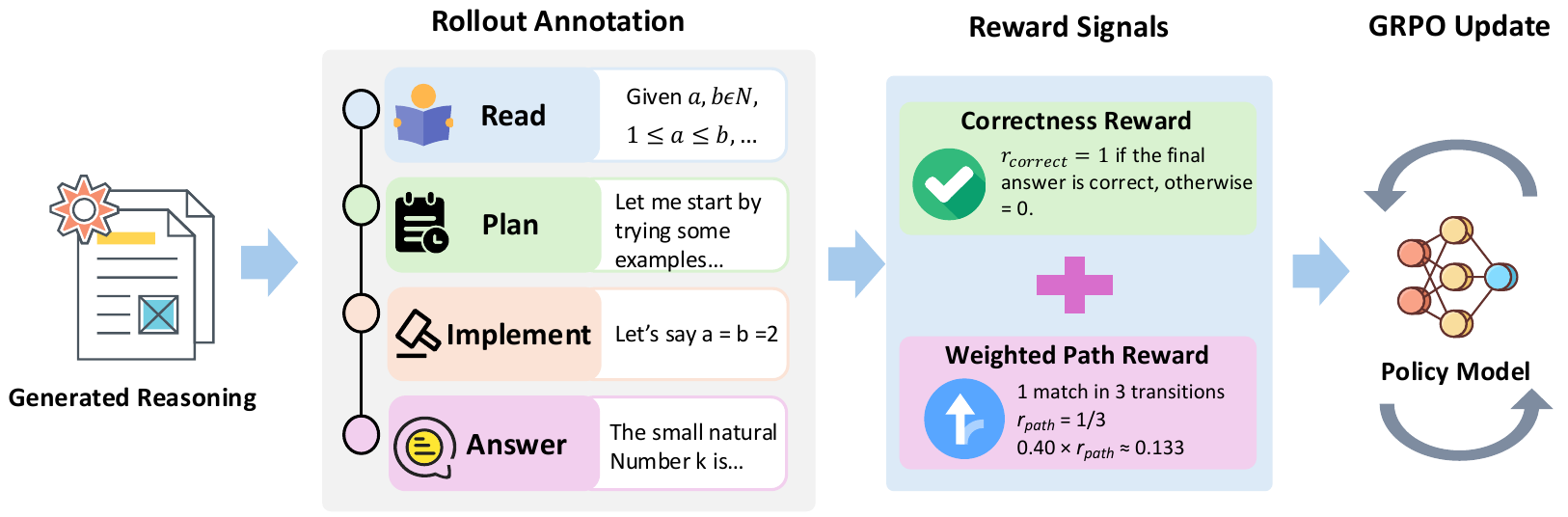}
    \caption{
\textbf{    Overview of the path-reward validation procedure.}
    }
    \label{fig:path_reward_pipeline}
\end{figure*}

\section{Implementation Details of Path-Reward Training}
\label{app:path_reward}

The implementation of path-reward training is summarized in
Figure~\ref{fig:path_reward_pipeline}. For each training prompt, the current policy generates a group of four complete rollouts. Each rollout is segmented into sentences and passed to the ThinkARM annotator, which assigns one of the eight reasoning-behavior labels to every sentence. The resulting ordered labels are used to construct the adjacent behavior transitions required by the path-level reward.

As is shown in figure~\ref{fig:path_reward_pipeline}, the correctness reward is computed from the final answer using the same answer normalization and verification procedure as the standard GRPO training. The path reward is computed online from the annotated behavior sequence. In the implementation, the path signal is represented by the proportion of adjacent transitions that match the predefined target set. The annotation and reward calculation are performed for every rollout before the GRPO update.  In all experiments, the path-reward coefficient is set to
$\lambda=0.40$. The complete rollout reward is:

\begin{equation}
R
=
r_{\mathrm{correct}}
+
\lambda r_{\mathrm{path}},
\end{equation}

For each prompt, the four rollout rewards are
normalized within the group to obtain the relative advantages used by GRPO.

\section{Annotation Protocol for Mathematical Reasoning}
\label{app:annotation_protocol}

For analyzing LLM-generated reasoning on mathematical problems, we adopt the
sentence-level annotation scheme and guidebook introduced by ThinkARM~~\citep{li2026schoenfeld}.
ThinkARM likewise investigates mathematical reasoning in LLMs, and its
adaptation of Schoenfeld's episode framework and eight-category taxonomy has
received broad recognition in the LLM community. Each sentence is assigned one primary behavior based on both its
content and the surrounding context.

\subsection{Annotator Selection}
\label{app:annotator_selection}

For the annotation-agreement pilot, we sampled 100 responses from each of the
four domains, including 50 low-level and 50 high-level responses per domain.
These 400 responses were manually annotated by mathematics students to construct the human-annotated gold set. We then evaluated GPT-5.5, Opus-4.8, and Gemini-3.1-Pro against this gold set using sentence-level accuracy and Cohen's $\kappa$. As is shown in Table~\ref{tab:annotation_agreement}, GPT-5.5 achieved the highest overall agreement and was therefore selected for subsequent large-scale annotation.

\subsection{Eight ThinkARM Behavioral Categories}
\label{app:label_definitions}

Table~\ref{tab:thinkarm_behavior_definitions} summarizes the eight ThinkARM behavior categories, their operational definitions, distinguishing boundaries, and potential keyword indicators used during sentence-level annotation.

\begin{table*}[t]
\centering
\caption{\textbf{Definitions}, \textbf{distinguishing boundaries}, and \textbf{potential keyword indicators} for the eight ThinkARM reasoning behaviors.}
\label{tab:thinkarm_behavior_definitions}

\definecolor{resultshead}{rgb}{0.90666,0.94510,0.97804}

\small
\setlength{\tabcolsep}{5pt}
\renewcommand{\arraystretch}{1.08}
\begin{tabularx}{\textwidth}{>{\centering\arraybackslash}m{1.65cm}
>{\raggedright\arraybackslash}X >{\raggedright\arraybackslash}X}
\toprule
\rowcolor{resultshead}
\textbf{Behavior} & \textbf{Definition and distinguishing boundary}
& \textbf{Potential keywords/indicators} \\
\midrule
\textbf{Read} & Extracts or restates the given information, conditions, and goal of the problem. It is limited to understanding the input; analysis, evaluation, and solution operations are not Read. & ``The question asks'', ``we are given'', ``the goal is'', ``the problem requires'', ``the choices are'' \\
\textbf{Analyze} & Constructs or recalls relevant theories, introduces relationships, and makes certain logical inferences. It explains the mathematical basis without concrete substitution or calculation. & ``According to'', ``we can define'', ``this implies'', ``therefore'', ``based on this'', ``we can infer'', ``let's recall'' \\
\textbf{Plan} & Announces and commits to the next step or an overall solution strategy before execution. Definite intent distinguishes it from the uncertainty of Explore; ``let's verify'' is Verify. & ``Next'', ``the next step is'', ``we need to'', ``let's proceed'', ``the plan is'', ``we should first'', ``I will now'' \\
\textbf{Implement} & Carries out the mathematics, including setting notation, substitutions, calculations, diagram construction, case enumeration, and generation of intermediate results. & ``Substituting'', ``expanding'', ``the matrix becomes'', ``let me set'', ``let's denote'', displayed equations or concrete calculations \\
\textbf{Explore} & Generates a tentative idea, alternative approach, analogy, guess, or trial without commitment to a solution path. Any subsequent analysis, calculation, or check receives its own functional label. & ``Maybe'', ``perhaps'', ``what if'', ``another possibility'', ``could this be'', ``alternatively'', ``let's try'' \\
\textbf{Verify} & Judges the correctness, consistency, feasibility, or simplicity of a result or method, using checks, comparisons, alternative derivations, or bounds. & ``Double-check'', ``consistent with'', ``plugging it back in'', ``let's confirm'', ``check again'', ``is there any mistake'', ``verify'' \\
\textbf{Monitor} & Expresses a brief meta-level pause, hesitation, self-monitoring, or transition without substantive mathematical content. & ``Hmm'', ``wait'', ``let me think'', ``okay'', ``let's see'', ``hold on'' \\
\textbf{Answer} & Directly states the solution or conclusion for the given problem, either as a final or provisional answer; intermediate calculation results are not Answer. & ``The answer is'', ``hence the result is'', ``the final answer is'', ``therefore'' \\
\bottomrule
\end{tabularx}
\end{table*}

\subsection{Prompt Template for Annotation}
\label{app:annotation_prompt}

Every annotator receives the same sentence segmentation, guidebook, problem, preceding context, and current batch. Responses are segmented with the ThinkARM sentence splitter and processed in batches of 20 sentences. Future sentences are not shown. The following box presents the annotation prompt template with placeholders populated for each individual response.

\begin{figure*}[!t]
\centering
\begin{tcolorbox}[
  enhanced,
  width=\textwidth,
  colback=white,
  colframe=cyan!60!black,
  colbacktitle=cyan!65!black,
  coltitle=white,
  fonttitle=\large\bfseries,
  title=Prompt Template for ThinkARM Annotation,
  boxed title style={sharp corners},
  left=4mm,right=4mm,top=3mm,bottom=3mm,
  boxrule=0.8pt
]
\small
In this project, we aim to analyze the reasoning process of current large
language models (LLMs) with advanced reasoning capabilities, i.e., Large
Reasoning Models (LRMs), based on a modified version of Alan Schoenfeld's
(1985) ``Episode-Timeline'' framework for problem-solving. Given the model
response, annotate its sentence-level behavior with eight categories:
Read, Analyze, Explore, Plan, Implement, Verify, Monitor, and Answer.

\medskip

The [Guidebook]--[End of the Guidebook] section provides the detailed
definitions and examples of each category. The [Math Problem]--[End of the
Math Problem] section provides the problem. The [Overall Response]--[End of
the Overall Response] section provides the complete model response. The
[Previous Context]--[End of the Previous Context] section provides the
preceding sentences and their annotations. The [Input]--[End of the Input]
section provides the sentences to annotate, and the [Format]--[End of the
Format] section specifies the output format.

\medskip

\textbf{[Guidebook]}\\
\textit{(Guidebook Content)}\\
\textbf{[End of Guidebook]}\\[4pt]
\textbf{[Math Problem]}\\
\textit{(The Question)}\\
\textbf{[End of the Math Problem]}\\[4pt]
\textbf{[Overall Response]}\\
\textit{(The Complete Model Response)}\\
\textbf{[End of the Overall Response]}\\[4pt]
\textbf{[Previous Context]}\\
The previous sentences are:
\textit{(Previous batch sentences and labels)}\\
\textbf{[End of Previous Context]}\\[4pt]
\textbf{[Input]}\\
The following sentences need to be classified:\\
\textit{([1] sentence 1; [2] sentence 2; \ldots;
[batch\_num] sentence $n$)}\\
\textbf{[End of Input]}\\[4pt]
\textbf{[Format]}\\
Return JSON containing an index, a short rationale, and one category for
each sentence:\\
\texttt{\{"sentences": [\{"index": "sentence index",}\\
\texttt{\hspace*{2em}"reason": "short rationale",}\\
\texttt{\hspace*{2em}"category": "one of the eight categories"\}]\}}\\
\textbf{[End of Format]}

\medskip

Annotate only the sentences in [Input], follow their indices exactly, and
return one category and a short rationale for every input sentence.

\end{tcolorbox}
\end{figure*}

\end{document}